%% file: main.tex
\documentclass[10pt,twocolumn,letterpaper]{article}
\usepackage[pagenumbers]{cvpr}

\usepackage[most]{tcolorbox}
\usepackage{xcolor}
\usepackage{cuted}
\usepackage{caption}

\definecolor{cvprblue}{rgb}{0.21,0.49,0.74}
\usepackage[pagebackref,breaklinks,colorlinks,allcolors=cvprblue]{hyperref}

\definecolor{geomOrange}{RGB}{210,90,20}
\definecolor{motionGreen}{RGB}{85,140,65}
\definecolor{jointGold}{RGB}{160,120,15}

\input{preamble}

\def\confName{CVPR}
\def\confYear{2027}
\title{Rigging Verified Rigid Units via Latent Motion-Grounded Kinematics\\for Single-Image Articulated Object Generation}
\author{
    Suin Lee \quad
    Jiho Choi \quad
    Seojeong Park \quad
    Inha Kang \quad
    Hyunjung Shim$^{\dagger}$
    \\[0.5em]
    KAIST AI
    \\[0.3em]
    {\small
    \texttt{\{suinlee, jihochoi, seojeong.park, rkswlsj13, kateshim\}@kaist.ac.kr}
    \enspace\textbar\enspace
    \href{https://adios42.github.io/Rivet_Project_Page/}
    {\textbf{Project Page}}}
}
\newif\ifarxiv{}
\arxivtrue{}
\begin{document}
\raggedbottom
\maketitle

\begingroup
\renewcommand{\thefootnote}{\fnsymbol{footnote}}
\footnotetext[2]{Corresponding author.}
\endgroup

\etocdepthtag.toc{main}

\input{sections/0_abstract}
\input{sections/1_introduction}
\input{sections/2_related_work}
\input{sections/3_method}
\input{sections/4_experiment}

\input{sections/5_conclusion}

\clearpage
\input{sections/X_suppl}

\clearpage
{\small
\bibliographystyle{ieeenat_fullname}
\bibliography{main}
}

\end{document}

%% file: preamble.tex
\usepackage{multirow}
\usepackage{array}
\usepackage{microtype}
\usepackage{placeins}
\usepackage{etoc}
\definecolor{cvprblue}{rgb}{0.21,0.49,0.74}
\definecolor{codexnavy}{HTML}{526B8A}
\definecolor{codexpale}{HTML}{EDF1F7}
\usepackage[pagebackref,breaklinks,colorlinks,allcolors=cvprblue]{hyperref}
\usepackage[capitalize,nameinlink,noabbrev]{cleveref}
\newif\ifcodexmarks
\codexmarkstrue

\newcommand{\jointtoken}{\texttt{<JOINT>}}
\graphicspath{{assets/}}

%% file: sections/0_abstract.tex
\input{figures/simulation}
\begin{abstract}
Generating articulated 3D objects from a single image requires recovering complete rigid parts, including occluded components, and accurately estimating their kinematic relationships. However, existing methods struggle to retain the geometric knowledge of pretrained generative models and translate functional knowledge into accurate articulation. Direct joint regression also overlooks how joint errors affect articulated motion. To address these limitations, we propose a two-phase framework that preserves pretrained geometric priors while grounding functional knowledge in precise articulation. First, a kinematics-aware verifier refines and selects among multiple candidate part decompositions from a frozen 3D generator to obtain geometrically complete, kinematically meaningful parts. Second, given the selected part decomposition, explicit--latent kinematic modeling incorporates a 3D MLLM's functional knowledge into precise joint estimation through kinematically contextualized hidden states and geometric cues. We further introduce latent motion grounding to supervise joint estimation through part transformations across articulated states, considering motion limits imposed by geometric interference and mechanical constraints. Experiments on PartNet-Mobility, Artiverse, and Lightwheel demonstrate superior part-level geometric accuracy in rest and articulated states. These improvements extend to categories unseen during articulation training.
\end{abstract}
\vspace{-0.5em}

%% file: figures/simulation.tex
\begin{strip}
    \centering
    \resizebox{0.96\textwidth}{!}{
        \includegraphics{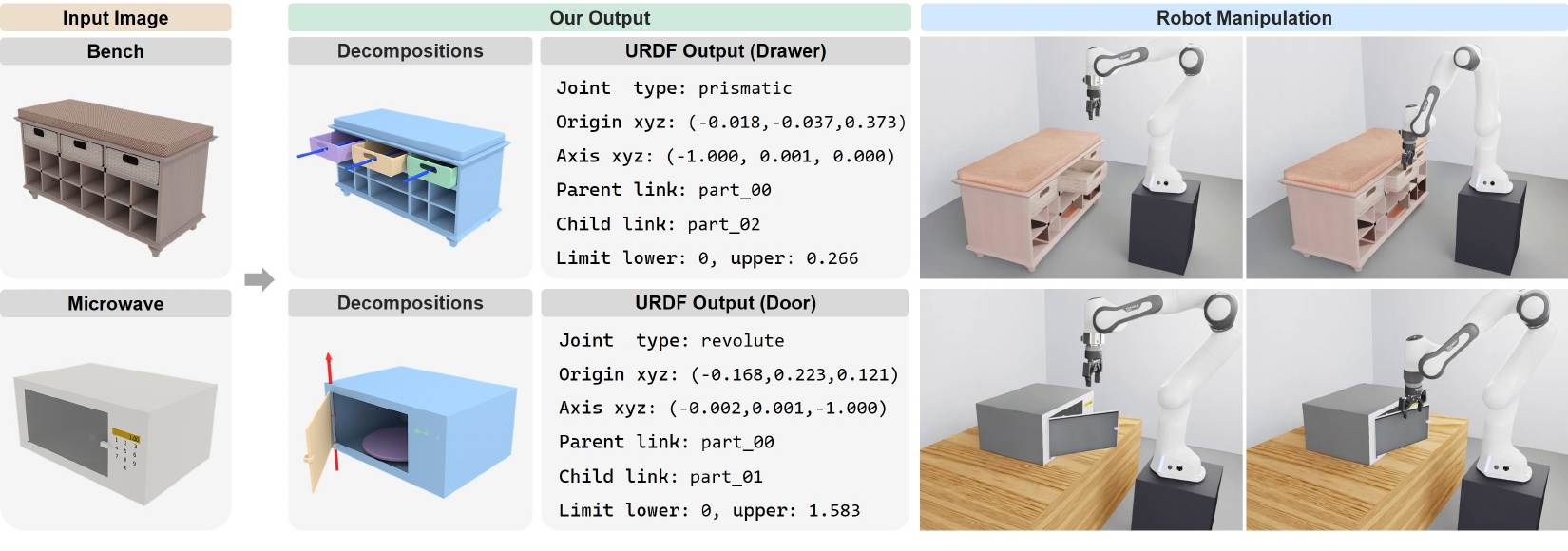}
    }
    \vspace{-1.0em}
    \captionsetup{hypcap=false}
    \captionof{figure}{
        \textbf{Robot manipulation using our generated articulated objects.} Our method generates a storage bench (top) and microwave (bottom) from single images, producing part decompositions and URDFs with predicted joint parameters and collision geometry. In Isaac Sim~\cite{nvidia_isaac_sim}, a Franka arm equipped with the pretrained $\pi_{0.5}$-DROID policy~\cite{intelligence2025pi_,khazatsky2024droid} follows language instructions to close the drawer and door without fine-tuning. Frames show the scene before (left) and during (right) closing.
    }
    \label{fig:simulation}
\end{strip}

%% file: sections/1_introduction.tex
\section{Introduction}\label{sec:introduction}
Recent advances in generative modeling enable increasingly realistic 3D representations of object shape and appearance from limited visual observations, including a single image~\cite{xiang2025structured, zhao2025hunyuan3d, long2024wonder3d, hong2024lrm, tang2024lgm}. Yet, visual fidelity alone does not make them suitable for interaction. Fine-grained interaction in robotic manipulation, embodied simulation, and interactive virtual environments~\cite{xiang2020sapien, szot2021habitat, nvidia_isaac_sim} relies on representing an object's rigid parts, including those occluded in the input image. Such interaction also depends on a kinematic structure governing the rigid parts' relative motion (see~\cref{fig:simulation}).
\input{figures/motivation}

Rigid parts and kinematic structure are both defined by motion: a rigid part is a unit whose points move together, and the kinematic structure specifies how these units move relative to one another. Existing methods, however, do not consistently build parts and joints around this shared motion. This gap leads to three challenges. (\textbf{C1}) The generated geometry must recover complete rigid parts, each forming a unit that moves together, including occluded or internal components, while generalizing across object categories. Methods that extend object-level 3D generators~\cite{cao2026physx,li2026urdf} often miss independently moving components, while those adapting generators to articulation data~\cite{cao2026physx-any,liu2026pact} can compromise pretrained geometric priors. Pretrained part-aware generators~\cite{tang2026efficient, yan2025x} preserve these priors and complete occluded parts. However, their part granularity follows artist conventions rather than shared motion, splitting rigid components or merging independently moving ones.

(\textbf{C2}) Inferring how these units move relative to one another requires both functional understanding of rigid-part relationships and spatially precise joint estimation. Existing methods capture only one of the two. Geometry-based methods~\cite{li2026particulate} and generative feature-based methods~\cite{cao2026physx,liu2026pact} estimate joint parameters from geometry alone, which may miss the functional roles of parts. Conversely, MLLM-based approaches~\cite{li2026urdf} leverage functional knowledge, but this knowledge does not directly translate into spatially precise joint axes and origins.

(\textbf{C3}) Because all points of a part move together, even small errors in joint axes or origins can displace the entire part substantially, depending on its geometry and articulation state. However, existing methods primarily rely on direct joint-parameter regression~\cite{cao2026physx,cao2026physx-any,liu2026pact,li2026urdf,li2026particulate}, without explicitly accounting for the resulting geometric deviations across articulated states or the motion limits imposed by geometric interference and mechanical constraints~\cite{fu2024capt}. As shown in~\cref{fig:motion_precision}, motion-based supervision improves joint estimation under strict error thresholds, motivating the consideration of part displacements induced by joint errors.

To address these challenges, we propose a two-phase framework built on this shared-motion principle. In the first phase, a frozen pretrained part-aware 3D generator~\cite{tang2026efficient} produces multiple candidate part decompositions, which a kinematics-aware verifier refines and selects by whether each part forms a single unit of shared motion and is geometrically complete. This enables kinematically meaningful part generation without compromising the pretrained generator's geometric priors (\textbf{C1}).

In the second phase, explicit--latent kinematic modeling infers how these units move by bridging functional understanding and spatially precise joint estimation (\textbf{C2}). A 3D MLLM~\cite{xu2024pointllm} interprets the selected parts and describes their functional roles, connectivity, and joint types. The hidden representations of joint-specific tokens from the description then condition a geometry-aware motion module to estimate continuous joint axes and origins. Finally, latent motion grounding applies the predicted transformation to all points of each part across sampled motion states (\textbf{C3}). Together, these components connect high-level functional knowledge with spatially precise articulation while learning bounded motion responses that reflect geometric and mechanical constraints.

Experiments on PartNet-Mobility~\cite{xiang2020sapien}, Artiverse~\cite{iliash2026artiverse}, and Lightwheel~\cite{lightwheel2025simready}, including object categories unseen during articulation training, demonstrate the effectiveness of our framework. Compared with existing approaches, our method achieves superior part-level geometric accuracy across both rest and articulated states, improves joint-axis and origin estimation, and reduces inter-part overlap during articulation.

Our main contributions are summarized as follows:
\begin{itemize}
    \item We introduce a kinematics-aware part verification framework that refines and selects part decompositions from a frozen pretrained 3D generator, aligning the parts with rigid motion units while preserving its geometric priors.
    \item We propose explicit--latent kinematic modeling that leverages the functional knowledge of a 3D MLLM for kinematic description and enables precise joint estimation through geometry-conditioned latent representations.
    \item We introduce latent motion grounding that supervises joint predictions through their induced 3D transformations, improving joint-parameter accuracy and enabling the learning of bounded motion responses.
    \item We demonstrate improvements in part-level geometry across rest and articulated states, as well as joint-axis and origin estimation, on three datasets, including generalization to categories unseen during articulation training.
\end{itemize}

%% file: figures/motivation.tex
\begin{figure}[t]
\centering
\resizebox{0.96\linewidth}{!}{%
    \includegraphics{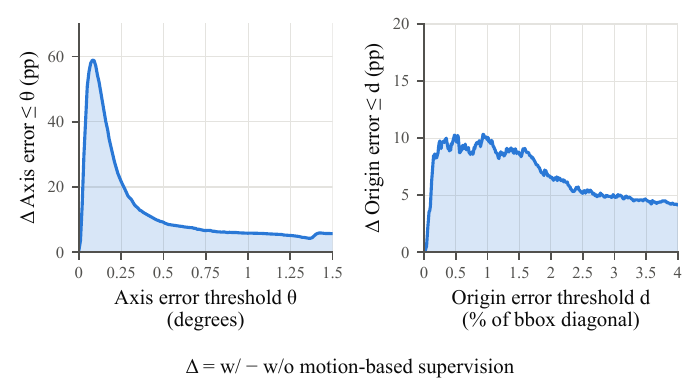}%
}
\vspace{-0.5em}
\caption{\textbf{Effect of motion-based supervision on joint precision.}
Improvements from motion-based supervision across varying
axis-error (left) and origin-error (right) thresholds.
$\Delta$ denotes percentage-point gains
(w/ $-$ w/o motion-based supervision).}
\label{fig:motion_precision}
\vspace{-1.2em}
\end{figure}

%% file: sections/2_related_work.tex
\section{Related Work}\label{sec:related_work}
\subsection{Part-aware Generation}
\label{subsec:rel_part_generation}
Recent object-level 3D generative models have achieved remarkable geometric fidelity~\cite{xiang2025structured,zhao2025hunyuan3d,long2024wonder3d,hong2024lrm,tang2024lgm}. However, their monolithic representations limit fine-grained interaction. To address this limitation, part-aware 3D generation methods have emerged~\cite{tang2026efficient, yang2025omnipart, yan2025x, ding2026fullpart, he2026unipart, lin2026partcrafter}. PartPacker~\cite{tang2026efficient} introduces dual volume packing to efficiently generate complete, interleaved parts from a single image. Despite its effectiveness, the generated decompositions are not explicitly optimized for kinematically meaningful part granularity and geometric consistency under articulation. OmniPart~\cite{yang2025omnipart} enables controllable part generation through mask-guided structure planning, but relies on additional 2D part segmentation. X-Part~\cite{yan2025x} achieves high-fidelity part decomposition and completion using part bounding boxes and semantic features extracted from a pre-existing 3D mesh. Our approach builds upon the rich geometric priors of such pretrained part-aware generators, employing a kinematics-aware verifier to guide candidate decompositions toward kinematically meaningful part granularity and geometric completeness, without further training or conditioning the underlying generator.

\subsection{Single-Image Articulated Object Generation}
\label{subsec:rel_articulated}
Single-image articulated object generation requires accurate part-aware 3D geometry and kinematic structure prediction. For part generation, retrieval-based methods~\cite{le2025articulate,liu2025singapo} assemble database parts but struggle with image-specific geometry. Pretrained object-level generators~\cite{li2026urdf,cao2026physx} and part-level generative adaptations~\cite{cao2026physx-any,liu2026pact} face difficulties with occluded components or category generalization. For kinematic prediction, VLM-based methods~\cite{le2025articulate,qiu2025articulate,cao2026physx-any} use functional knowledge to infer part relationships and joint parameters but lack spatial precision. Others jointly infer part segmentation and kinematic parameters from 3D geometry~\cite{li2026urdf,li2026particulate} or regress joint parameters from generative features~\cite{cao2026physx,liu2026pact}. However, direct joint regression does not explicitly account for geometric deviations across articulated states. PARIS~\cite{liu2023paris} constrains joint parameters through rendering consistency across two observed states but requires multi-view observations. CAPT~\cite{fu2024capt} and MoRE~\cite{zheng2026more} supervise joint estimation through induced motion at a fixed rotation and sampled articulation states, respectively, without explicitly modeling motion limits arising from geometric interference. Our approach instead grounds MLLM-derived kinematic representations in local 3D geometry, including contact regions and neighboring parts, providing spatial cues for potential geometric interference. It further supervises motion-conditioned predictions using boundary-clipped targets beyond valid joint ranges, enabling bounded motion responses without explicit limit regression.

%% file: sections/3_method.tex
\section{Method}\label{sec:method}
Single-image articulated object generation involves not only accurate rigid-part geometry but also motion-consistent part decomposition and precise joint estimation. Building on this shared-motion principle, the rich geometric priors of pretrained PartPacker~\cite{tang2026efficient} and the functional knowledge of PointLLM~\cite{xu2024pointllm} motivate our two-phase framework, as illustrated in~\cref{fig:Overview}. In Phase 1, a kinematics-aware verifier refines and selects generated decompositions to recover geometrically complete rigid motion units. In Phase 2, explicit--latent kinematic modeling bridges functional understanding and precise joint estimation, while latent motion grounding supervises the resulting part displacements.

\input{figures/Overview}

\subsection{Problem Formulation}\label{subsec:preliminaries} 
Given a single image $I$, our goal is to generate an articulated 3D object $\mathcal{A}=(\mathcal{P},\mathcal{K})$, where $\mathcal{P}=\{P_k\}_{k=1}^{M}$ denotes the geometries of $M$ rigid parts and $\mathcal{K}$ specifies their kinematic structure. We represent $\mathcal{K}$ as a rooted tree with a base part $b$, where each non-root part $k$ is connected to its parent $\pi(k)$ by a joint of type $t_k \in \{\mathrm{fixed}, \mathrm{prismatic}, \mathrm{revolute}, \mathrm{continuous}, \mathrm{both}\}$. Here, the $\mathrm{both}$ type has two degrees of freedom (DOFs) corresponding to revolute and prismatic motions, whereas the $\mathrm{continuous}$ type allows unbounded rotation. For each movable DOF $j\in\mathcal{J}$, the motion is parameterized by a unit axis $\boldsymbol{\ell}_j$ and a joint origin $\mathbf{q}_j$ (a reference point on the axis), both defined in a common object coordinate system. For each bounded DOF, we additionally define a motion range $\mathcal{R}_j=[\varphi_j^{\min},\varphi_j^{\max}]$, where $\varphi_j$ denotes a rotation angle or translation distance. The resulting structure can be converted into Unified Robot Description Format (URDF) by specifying the associated link and joint frames.

\subsection{Kinematics-Aware Part Verification}
\label{subsec:kinematic_aware_part_generation}
Although PartPacker~\cite{tang2026efficient} generates detailed 3D parts, its part boundaries follow artist-created annotations. These annotations vary in part granularity and geometric completeness. This mismatch leads to three common failure modes. (i) \textit{Over-merging} combines independently moving components into a single part. (ii) \textit{Over-fragmentation} splits a single rigid motion unit into multiple parts. (iii) \textit{Geometric incompleteness} leaves object geometry missing, particularly occluded surfaces or internal components.

To address these issues, we design a kinematics-aware verifier with quality scores tailored to these failure modes, inspired by IoU-based mask quality estimation in 2D segmentation~\cite{huang2019mask,kirillov2023segment}. The generator is kept frozen to preserve PartPacker's pretrained geometric priors and produces $N$ candidate decompositions $\{\mathcal{P}^{(n)}\}_{n=1}^{N}$ conditioned on $I$. The verifier then guides candidate refinement and selection based on the predicted quality scores. 

\subsubsection{Verifier Design and Training}
\label{subsubsec:kinematic_aware_verifier}
The verifier predicts three quality scores corresponding to the failure modes: (i) part-level purity $\hat{\rho}_k$ for detecting over-merging, (ii) part-level coverage $\hat{\kappa}_k$ for detecting over-fragmentation, and (iii) object-level geometric incompleteness $\hat{m}$ for filtering candidates with missing geometry. To recover over-fragmented candidates rather than simply rejecting them, it additionally predicts pairwise rigid affinity $\hat{a}_{kk'}$. Architectural details of the verifier are provided in the supplementary material.

For verifier training, each training object is associated with multiple augmented part decompositions varying in granularity and geometric completeness. Let $\mathcal{P}^*=\{P_g^*\}_{g=1}^{M^*}$ denote the ground-truth (GT) rigid-part decomposition and $\mathcal{P}^{\mathrm{aug}}=\{P_k\}_{k=1}^{M_{\mathrm{aug}}}$ an augmented decomposition. For each part $P_k\in\mathcal{P}^{\mathrm{aug}}$, we define \textit{purity} and \textit{coverage} as
\begin{equation}
\rho_k^*=\frac{|P_k\cap P_{g_k^*}^*|}{|P_k|},
\qquad
\kappa_k^*=\frac{|P_k\cap P_{g_k^*}^*|}{|P_{g_k^*}^*|},
\label{eq:part_quality}
\end{equation}
where $g_k^*=\arg\max_g |P_k\cap P_g^*|$ denotes the index of the GT rigid part with the largest overlap with $P_k$. Purity measures how exclusively an augmented part belongs to a single GT rigid part, with low purity indicating that distinct GT rigid parts have been incorrectly merged. Coverage measures how completely an augmented part recovers its matched GT rigid part, with low coverage often indicating that the GT rigid part has been split across multiple augmented parts. \textit{Rigid affinity} $a_{kk'}^*=\mathbf{1}[g_k^*=g_{k'}^*]$ indicates whether parts $P_k$ and $P_{k'}$ are matched to the same GT rigid part. Finally, the \textit{geometric incompleteness} label $m^*=\mathbf{1}[\mathcal{S}_{\mathrm{rem}}\neq\emptyset]$ indicates whether object geometry is missing, with $\mathcal{S}_{\mathrm{rem}}$ denoting the removed surface region. 

We apply binary cross-entropy (BCE) to all four predictions, using soft targets for purity and
coverage and binary targets for affinity and incompleteness. The affinity loss is computed only for
decompositions without fused parts to avoid ambiguous pairwise labels. The total objective is
\begin{equation}
\mathcal{L}_{\mathrm{verify}}=
\mathcal{L}_{\mathrm{pur}}
+\mathcal{L}_{\mathrm{cov}}
+\mathcal{L}_{\mathrm{aff}}
+\mathcal{L}_{\mathrm{miss}}.
\label{eq:verifier_loss}
\end{equation}

\subsubsection{Refinement and Selection}
\label{subsubsec:refinement_and_selection}
The final kinematically aligned decomposition $\hat{\mathcal{P}}$ is obtained from $N$ candidates through three steps. (i) \textit{Consolidation} merges parts $P_k^{(n)}$ and $P_{k'}^{(n)}$ when their predicted rigid affinity satisfies $\hat{a}_{kk'}^{(n)}>\tau_a$. (ii) \textit{Filtering} rejects candidates whose predicted geometric incompleteness satisfies $\hat{m}^{(n)}>\tau_m$, where $\tau_a$ and $\tau_m$ denote affinity and incompleteness thresholds. (iii) \textit{Selection} ranks remaining candidates using aggregated predicted part-level purity and coverage scores and selects the highest-ranked candidate as $\hat{\mathcal{P}}=\{\hat P_k\}_{k=1}^{\hat M}$. Consolidation addresses fragmentation within rigid motion units, while filtering and selection favor geometrically complete candidates with well-aligned part boundaries.

\input{figures/Phase2_overview}
\subsection{Explicit-Latent Kinematic Modeling}
\label{subsec:explicit-latent_modeling}
The selected decomposition $\hat{\mathcal{P}}$ provides the rigid geometric units for subsequent articulation modeling. To infer kinematic relationships among these parts, PointLLM~\cite{xu2024pointllm} is adapted to interpret the generated 3D geometry, including parts occluded in the input image. During adaptation, articulation-specific samples are mixed with the original training data to retain its pretrained functional knowledge.

The framework then draws on this knowledge through two pathways, as illustrated on the right of~\cref{fig:Overview}. \textit{Explicit kinematic description} infers part functions and relationships that can be expressed in language. In contrast, continuous properties such as joint axes, origins, and motion ranges are difficult to specify precisely through text alone. To address this, the motion module employs \textit{contextualized joint tokens} to capture joint-related information from the LLM's latent representations and ground it into continuous 3D joint parameters, enabling more accurate joint parameter estimation.

\subsubsection{Explicit Kinematic Description}
Explicit kinematic description begins by identifying the functional roles of individual parts and describing parent--child relationships and joint types (see \cref{fig:phase2_overview}). The resulting description establishes the kinematic structure for subsequent continuous parameter estimation. A \jointtoken{} is then assigned to each movable DOF $j\in\mathcal{J}$ following the kinematic description of its moving part. A joint of type $\mathrm{both}$ receives two tokens, one for its prismatic DOF and the other for its revolute DOF. The hidden state of each token, denoted by $\mathbf{h}_j$, carries the preceding semantic and kinematic context to the motion module.

\subsubsection{Motion Module}
Accurate joint axis and origin estimation benefit from both functional context and local geometric evidence. To capture this geometric information, we sample a local point cloud $\mathcal{X}_j=\{\mathbf{p}_{ji}\in\mathbb{R}^3\}_{i=1}^{N_{\mathrm{pt}}}$ from the moving part, its contact regions, and surrounding parts. A point encoder with self-attention extracts geometric features from the relative coordinates, colors, and semantic roles of these points.

To integrate functional and geometric information, the hidden state $\mathbf{h}_j$ of each \jointtoken{} is projected into a joint query $\mathbf{z}_j \in \mathbb{R}^{D}$ through an MLP. The joint queries first exchange information through self-attention to capture dependencies among DOFs, and then attend to their corresponding geometric features through cross-attention. The resulting representations integrate functional context with local geometric evidence and are passed to separate regression heads for joint axis and origin estimation.

The axis head predicts a Plücker representation $\hat{\mathbf{L}}_j \in \mathbb{R}^{6}$, whose first three components encode the normalized axis direction $\hat{\boldsymbol{\ell}}_j \in \mathbb{R}^{3}$ and whose remaining three encode an orthogonal moment used for auxiliary supervision. Since $\mathbf{L}_j$ and $-\mathbf{L}_j$ represent the same geometric line, the axis prediction is supervised by a sign-invariant L1 loss:
\begin{equation}
\mathcal{L}_{\mathrm{axis}}^{(j)}
=
\min_{\epsilon\in\{-1,1\}}
\left\|
\hat{\mathbf{L}}_j
-
\epsilon\mathbf{L}_j^{*}
\right\|_1,
\label{eq:axes_loss}
\end{equation}
where $\mathbf{L}_j^{*}$ denotes the GT Plücker representation. Prismatic DOFs receive direction-only supervision.

Using the pointwise voting method of~\cite{li2026particulate}, the origin head predicts offsets $\hat{\boldsymbol{\delta}}_{ji}$ from each point on the moving part to its closest point on the joint axis. The regression loss is
\begin{equation}
\mathcal{L}_{\mathrm{origin}}^{(j)}
=
\frac{1}{|\mathcal{O}_j|}
\sum_{i\in\mathcal{O}_j}
\left\|
\hat{\boldsymbol{\delta}}_{ji}
-
\boldsymbol{\delta}_{ji}^{*}
\right\|_1,
\label{eq:origin_loss}
\end{equation}
where $\mathcal{O}_j$ denotes the indices of points sampled from the moving part associated with DOF $j$, and $\boldsymbol{\delta}_{ji}^{*}$ is the GT offset to the joint axis. The final joint origin is obtained by taking the coordinate-wise median of the predicted point votes after adding the offsets to their corresponding points.

\subsection{Latent Motion Grounding}
\label{subsec:latent_motion_grounding}
To complement direct joint-parameter regression, the 3D MLLM provides latent representations through pose queries that capture how individual parts move and interact, as illustrated on the right of~\cref{fig:phase2_overview}. The motion module integrates these representations with part-centric geometric features to predict continuous part-level motions. By supervising motions within and beyond valid joint ranges, the module learns bounded articulation behavior that reflects the geometric and mechanical constraints encoded in joint limits.

\input{tables/Quanti_arti_gen}
\subsubsection{Motion-Conditioned Decoding}
A pose MLP projects each joint-token hidden state $\mathbf{h}_j$ into a base pose query, incorporating functional knowledge from the 3D MLLM into motion prediction. Three motion-conditioned pose queries are then formed by adding sinusoidal embeddings of sampled conditioning values $u_s\sim\mathcal{U}(-1.5,1.5)$, $s \in \{1,2,3\}$, to the base query.

Specifically, each conditioning value $u_s$ is mapped to a GT articulation state $\varphi_j^*(u_s)$, specifying a rotation angle or translation distance for the corresponding DOF:
\begin{equation}
\begin{aligned}
\varphi_j^*(u_s)
&=
\operatorname{clip}\left(
\alpha_j u_s,\,
\varphi_j^{\min,*},\,
\varphi_j^{\max,*}
\right),\\
\alpha_j
&=
\begin{cases}
\pi, & \text{revolute},\\
\frac{1}{2}d_j, & \text{prismatic},
\end{cases}
\end{aligned}
\label{eq:motion_target}
\end{equation}
where $d_j$ is the bounding-box diagonal of the moving part. The scaling factor $\alpha_j$ converts $u_s$ into a rotation angle or translation distance, and clipping restricts the resulting motion to the joint limits. Values of $\alpha_j u_s$ beyond the joint limits are clipped to the boundary states, enabling the model to learn bounded articulation behavior. Thus, each pose query corresponds to the GT articulation state $\varphi_j^*(u_s)$.

The three pose queries are processed alongside the joint queries $\mathbf{z}_j$ through shared attention blocks as well as attention to the corresponding geometric features. Each decoded pose query predicts a continuous-valued motion state $\hat{\varphi}_j(u_s)$. To estimate joint limits during inference, we evaluate $\hat{\varphi}_j(u)$ at 21 uniformly spaced values over $[-1.5,1.5]$, denoted by $\mathcal{U}_{\mathrm{test}}$. The estimated limits are then obtained as $\hat{\varphi}_j^{\min}=\min_{u\in\mathcal{U}_{\mathrm{test}}}\hat{\varphi}_j(u)$ and $\hat{\varphi}_j^{\max}=\max_{u\in\mathcal{U}_{\mathrm{test}}}\hat{\varphi}_j(u)$. No joint limits are estimated for continuous DOFs.

\subsubsection{Motion-Based Geometric Supervision}
The predicted joint parameters are used to transform points on the moving part, grounding the estimates in the resulting motion. Formally, the transformed position of a point $\mathbf{p}$ is given by
\begin{equation}
\mathcal{T}_j(\mathbf{p};\boldsymbol{\ell},\mathbf{q},\varphi)
=
\begin{cases}
\mathbf{q}+\mathbf{R}(\varphi,\boldsymbol{\ell})(\mathbf{p}-\mathbf{q}),
& \text{rotational},\\
\mathbf{p}+\varphi\boldsymbol{\ell},
& \text{prismatic},
\end{cases}
\label{eq:articulation}
\end{equation}
where rotational motion applies to revolute and continuous DOFs. Here, $\boldsymbol{\ell}$ and $\mathbf{q}$ denote the joint axis direction and origin, respectively, $\varphi$ represents the rotation angle or translation distance, and $\mathbf{R}(\varphi,\boldsymbol{\ell})$ is the rotation matrix computed using Rodrigues' formula. At each sampled conditioning value $u_s$, the predicted and GT posed points are obtained as
\begin{equation}
\begin{aligned}
\hat{\mathbf{p}}_{ji}(u_s)
&=
\mathcal{T}_j\left(
\mathbf{p}_{ji};
\hat{\boldsymbol{\ell}}_j,\hat{\mathbf{q}}_j,
\hat{\varphi}_j(u_s)
\right),\\
\mathbf{p}_{ji}^*(u_s)
&=
\mathcal{T}_j\left(
\mathbf{p}_{ji};
\boldsymbol{\ell}_j^*,\mathbf{q}_j^*,
\varphi_j^*(u_s)
\right).
\end{aligned}
\label{eq:posed_points}
\end{equation}
The motion loss measures the discrepancy between these posed points:
\begin{equation}
\mathcal{L}_{\mathrm{motion}}^{(j)}
=
\frac{1}{3|\mathcal{O}_j|}
\sum_{s=1}^{3}
\sum_{i\in\mathcal{O}_j}
\left\|
\hat{\mathbf{p}}_{ji}(u_s)
-
\mathbf{p}_{ji}^*(u_s)
\right\|_1.
\label{eq:motion_loss}
\end{equation}
This objective measures how errors in joint axes and origins affect part geometry across articulated states, complementing direct joint-parameter regression with motion-based geometric supervision. 

Finally, the overall module objective combines the language modeling loss with the joint parameter and motion prediction losses:
\begin{equation}
\begin{aligned}
\mathcal{L}_{\mathrm{module}}
={}& \mathcal{L}_{\mathrm{CE}}
+\frac{1}{|\mathcal{J}|}
\sum_{j\in\mathcal{J}}
\Big(
\mathcal{L}_{\mathrm{axis}}^{(j)}
+\mathcal{L}_{\mathrm{origin}}^{(j)}+\mathcal{L}_{\mathrm{motion}}^{(j)}
\Big).
\end{aligned}
\label{eq:final_module_loss}
\end{equation}
where $\mathcal{J}$ denotes the set of movable DOFs and $\mathcal{L}_{\mathrm{CE}}$ is the language modeling loss.

%% file: figures/Overview.tex
\begin{figure*}[t]
    \vspace{-0.5em}
    \centering
    \includegraphics[width=0.96\textwidth]{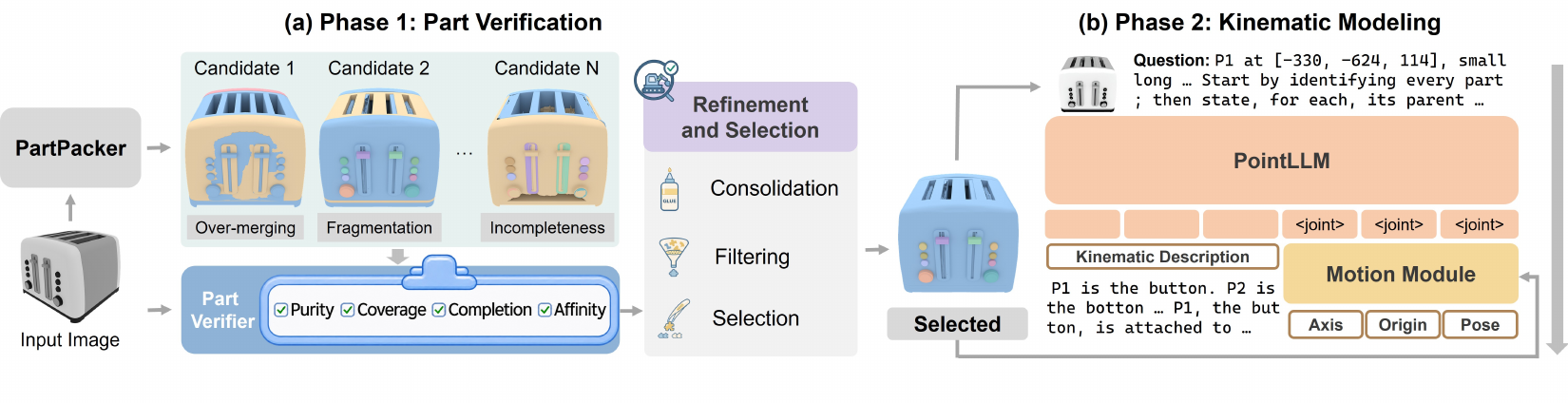} 
    \vspace{-2.0em}
    \caption{
        \textbf{Framework overview.}
        (a) \textit{Phase 1: Part Verification.} A frozen part generator~\cite{tang2026efficient} produces multiple candidate decompositions, which are refined through verification, consolidation, filtering, and selection.  
        (b) \textit{Phase 2: Kinematic Modeling.} PointLLM~\cite{xu2024pointllm} provides a language-based description of part functions and kinematic relationships, while contextualized joint tokens from its hidden states guide a geometry-based motion module to predict continuous joint parameters and motion states. The selected decomposition and predicted kinematic structure define the final articulated object.
    }
    \label{fig:Overview}
\vspace{-1.25em}
\end{figure*}

%% file: figures/Phase2_overview.tex
\begin{figure*}[t]
    \centering
    \includegraphics[width=0.98\textwidth]{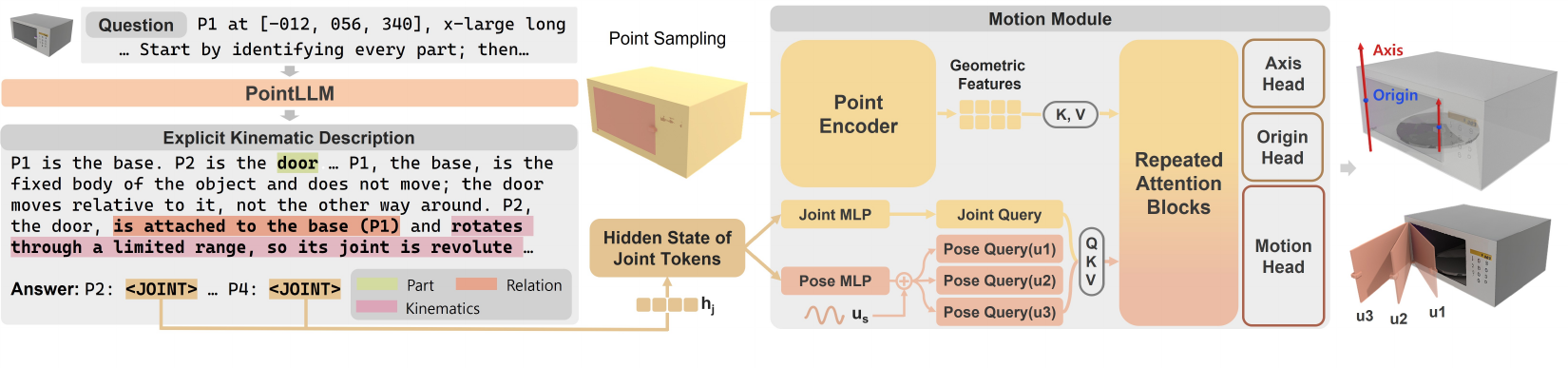}
    \vspace{-1.2em}
    \caption{
       \textbf{Details of Phase 2.}
       The left panel illustrates an example kinematic description with joint tokens associated with moving parts. Their hidden states are projected into joint queries and motion-conditioned pose queries through separate MLPs. Shared attention blocks integrate these queries with sampled part geometry to predict joint axes, origins, and motion states. A motion loss compares the resulting posed points with ground truth, encouraging more accurate joint parameter estimation.
    }
    \label{fig:phase2_overview}
\vspace{-1.3em}
\end{figure*}

%% file: tables/Quanti_arti_gen.tex
\begin{table*}[t!]
\vspace{-1em}
\centering
\small
\setlength{\tabcolsep}{2pt}
\renewcommand{\arraystretch}{1.05}
\caption{
\textbf{Quantitative comparison of generated part geometry} on PartNet-Mobility~\cite{xiang2020sapien}, Artiverse~\cite{iliash2026artiverse}, and Lightwheel~\cite{lightwheel2025simready} at rest (RS) and in articulated states (AS). $^{*}$ denotes results obtained after retraining on our training sets. $^{\dagger}$ indicates results omitted on PartNet-Mobility due to data leakage. Best results are highlighted in bold.
}
\vspace{-0.5em}
\resizebox{\textwidth}{!}{%
\begin{tabular}{@{}l*{6}{c}|*{6}{c}|*{6}{c}@{}}
\toprule

& \multicolumn{6}{c|}{\textbf{PartNet-Mobility}}
& \multicolumn{6}{c|}{\textbf{Artiverse}}
& \multicolumn{6}{c}{\textbf{Lightwheel}} \\

\cmidrule(lr){2-7}
\cmidrule(lr){8-13}
\cmidrule(lr){14-19}

& \multicolumn{2}{c}{$d_{\mathrm{PC}}\downarrow$}
& \multicolumn{2}{c}{$d_{\mathrm{CDist}}\downarrow$}
& \multicolumn{2}{c|}{$d_{\mathrm{gIoU}}\uparrow$}
& \multicolumn{2}{c}{$d_{\mathrm{PC}}\downarrow$}
& \multicolumn{2}{c}{$d_{\mathrm{CDist}}\downarrow$}
& \multicolumn{2}{c|}{$d_{\mathrm{gIoU}}\uparrow$}
& \multicolumn{2}{c}{$d_{\mathrm{PC}}\downarrow$}
& \multicolumn{2}{c}{$d_{\mathrm{CDist}}\downarrow$}
& \multicolumn{2}{c}{$d_{\mathrm{gIoU}}\uparrow$} \\

\cmidrule(lr){2-3}
\cmidrule(lr){4-5}
\cmidrule(lr){6-7}
\cmidrule(lr){8-9}
\cmidrule(lr){10-11}
\cmidrule(lr){12-13}
\cmidrule(lr){14-15}
\cmidrule(lr){16-17}
\cmidrule(lr){18-19}

\textbf{Method}
& RS & AS & RS & AS & RS & AS
& RS & AS & RS & AS & RS & AS
& RS & AS & RS & AS & RS & AS \\

\midrule

Articulate-Anything\cite{le2025articulate}
& 0.559 & 0.649 & 0.461 & 0.518 & -0.234 & -0.295
& 0.638 & 0.720 & 0.576 & 0.624 & -0.372 & -0.423
& 0.705 & 0.766 & 0.557 & 0.592 & -0.386 & -0.417 \\

URDF-Anything$^{*}$\cite{li2026urdf}
& 0.328 & 0.391 & 0.308 & 0.342 & 0.164 & 0.110
& 0.305 & 0.363 & 0.300 & 0.332 & 0.180 & 0.120
& 0.419 & 0.479 & 0.356 & 0.387 & 0.032 & -0.009 \\

PhysX-3D\cite{cao2026physx}
& 0.426 & 0.547 & 0.410 & 0.475 & 0.065 & 0.013
& 0.398 & 0.509 & 0.400 & 0.460 & 0.115 & 0.059
& 0.474 & 0.563 & 0.459 & 0.510 & 0.036 & -0.007 \\

PhysX-Anything\cite{cao2026physx-any}
& 0.528 & 0.565 & 0.389 & 0.416 & -0.096 & -0.126
& 0.533 & 0.588 & 0.399 & 0.435 & -0.152 & -0.182
& 0.718 & 0.788 & 0.528 & 0.575 & -0.287 & -0.321 \\

PAct$^{\dagger}$\cite{liu2026pact}
& -- & -- & -- & -- & -- & --
& 0.396 & 0.446 & 0.353 & 0.383 & 0.064 & 0.019
& 0.398 & 0.438 & 0.345 & 0.367 & 0.026 & -0.028 \\

\midrule

\textbf{Ours}
& \textbf{0.272} & \textbf{0.304}
& \textbf{0.238} & \textbf{0.259}
& \textbf{0.184} & \textbf{0.132}
& \textbf{0.255} & \textbf{0.313}
& \textbf{0.243} & \textbf{0.284}
& \textbf{0.249} & \textbf{0.171}
& \textbf{0.322} & \textbf{0.365}
& \textbf{0.300} & \textbf{0.323}
& \textbf{0.091} & \textbf{0.035} \\

\bottomrule
\end{tabular}%
}
\label{tab:arti_gen_results}
\vspace{-1.2em}
\end{table*}

%% file: sections/4_experiment.tex
\input{figures/Qualitative_result}
\section{Experiments}\label{sec:experiments}
\subsection{Experimental Setup}\label{subsec:experimental_details}
\paragraph{Datasets.}The Part Verifier is trained on PartNet-Mobility \cite{xiang2020sapien}, Artiverse \cite{iliash2026artiverse}, and GRScenes \cite{wang2024grutopia}, and PointLLM, equipped with the motion module, is fine-tuned on the PointLLM V2 annotation dataset \cite{xu2025pointllm}, PartNet-Mobility \cite{xiang2020sapien}, and Artiverse \cite{iliash2026artiverse}. We evaluate on PartNet-Mobility, Artiverse, and Lightwheel~\cite{lightwheel2025simready}. PartNet-Mobility and Artiverse span $46$ and $84$ categories, respectively, with $225$ evaluation objects each. Lightwheel contains $242$ simulation-ready 3D assets across $14$ categories from a separate asset source and is used exclusively for evaluation. Its unseen-category subset has $91$ objects from six categories absent from our articulation training sets.
\vspace{-1.0em}
\paragraph{Implementation Details.}The frozen PartPacker~\cite{tang2026efficient} generates $N=16$ candidate decompositions per image. The effect of varying $N$ on performance is shown in the supplementary material. The Part Verifier is trained on 91,706 decompositions from 6,943 objects for 20 epochs with AdamW (learning rate $3\times10^{-4}$, batch size 16). During refinement, parts are iteratively merged until the maximum predicted affinity is below $\tau_a=0.15$ and candidates with incompleteness above $\tau_m=0.9$ are discarded. For kinematic modeling, the language model of pretrained PointLLM-7B v1.2~\cite{xu2024pointllm} is fully fine-tuned, while its point encoder and projector remain frozen. The motion module is pretrained for 400 epochs using ground-truth descriptions, then jointly optimized with PointLLM at a learning rate of $10^{-5}$. 
\vspace{-1.0em}
\paragraph{Evaluation Protocol.}Following~\cite{li2026particulate,liu2025singapo}, we evaluate full-pipeline generation at rest (RS) and in articulated states (AS). Parts are matched once at rest via Hungarian matching on Chamfer distance, with a fixed penalty for unmatched parts. For AS, we move one DOF at a time over five states, with others at rest. Paired GT and predicted DOFs are compared at equal relative progress within their own ranges. We average scores from GT-DOF and predicted-DOF sweeps, keeping the counterpart at rest when no paired DOF exists. RS and AS use part Chamfer distance $d_{\mathrm{PC}}$ (L1), bounding-box center distance $d_{\mathrm{CDist}}$, and generalized IoU (gIoU). Part geometry uses scale-normalized Part F1 and Part CD (F1 threshold $0.01$). Type is accuracy over all GT movable joints. A joint is correct only if its part is matched at IoU $\geq 0.5$ and its motion type is correct (revolute/continuous or prismatic). Missing, unmatched, or fixed predictions count as incorrect. Axis and Origin use matched parts at IoU $\geq 0.5$. Axis is mean angular error in degrees. For rotational joints, Origin is the distance from the GT origin to the predicted axis line, normalized by the GT bounding-box diagonal.
\subsection{Single-Image Articulated Object Generation}
\label{subsec:articulated_object_generation}
\paragraph{Quantitative Comparisons.}
\cref{tab:arti_gen_results} compares our generated part geometry with Articulate-Anything~\cite{le2025articulate}, URDF-Anything~\cite{li2026urdf}, PhysX-3D~\cite{cao2026physx}, PhysX-Anything~\cite{cao2026physx-any}, and PAct~\cite{liu2026pact} at rest (RS) and in articulated states (AS). As with other baselines, differences between generated and GT meshes in scale, proportions, and part decomposition complicate joint matching and direct comparisons of joint locations. We therefore evaluate full-pipeline geometric accuracy, with AS metrics reflecting each method's predicted kinematics. Our method achieves the lowest distance errors and highest generalized IoU across all three datasets in both states, including assets from a separate source.
\vspace{-0.5em}
\paragraph{Qualitative Comparisons.}
\cref{fig:qualitative_generation} shows that methods adapting pretrained generators~\cite{cao2026physx,liu2026pact,cao2026physx-any} can distort geometry or produce implausible parts and joints, particularly for the remote control and dispenser. Segmentation-based generation~\cite{li2026urdf} can yield incomplete part boundaries, while object-level methods~\cite{cao2026physx,li2026urdf} struggle to recover occluded components, as shown by the drawer. In contrast, our method preserves pretrained part priors, generating complete, kinematically consistent parts with plausible joint axes and origins, as demonstrated by the blender and oven.
\input{tables/Quanti_part_gen}

\subsection{Component-Level Evaluation}
\label{subsec:component_level_eval}
\subsubsection{Part Decomposition}
\cref{tab:quanti_part_gen} evaluates generated part decompositions across three datasets. Our method achieves the highest Part F1 and lowest Part CD on all three, suggesting that kinematics-aware refinement and selection improve part-level geometric accuracy and alignment with rigid motion units.
\subsubsection{Joint Prediction}
\cref{tab:arti_gen_results} evaluates the full image-to-articulation pipeline, with AS metrics computed on generated parts transformed by each method's predicted kinematics. To evaluate joint prediction independently of part generation, we provide GT meshes to URDF-Anything~\cite{li2026urdf} and Particulate~\cite{li2026particulate}, which output both part segmentations and joint parameters. We then apply our Phase 2 to each method's predicted parts (w/ Our Joints) and compare the resulting joint prediction accuracy with that of the original method. \cref{tab:joint_prediction_comparison} reports these comparisons alongside our results using ground-truth parts (GT Seg). Our Phase 2 consistently reduces Axis and Origin errors. Type accuracy improves for URDF-Anything but decreases for Particulate, potentially due to ambiguities in predicted parts. The higher Axis errors of Ours (GT Seg) compared to Particulate w/ Our Joints can be attributed to differences in evaluation coverage: the former evaluates all parts, whereas the latter considers only successfully matched parts.
\input{tables/Quanti_joint_pred}
\subsection{Generalization to Unseen Categories}
\label{subsec:unseen_category_generalization}
Generalization is further evaluated on unseen object categories. As shown in~\cref{tab:ood_evaluation}, our method achieves the best RS/AS metrics across all evaluated methods. These findings suggest that preserving the rich part priors of pretrained generators and utilizing functional knowledge help mitigate the loss of generalization that may arise from articulation-specific training on limited categories and geometries.
\input{tables/Quanti_unseen}
\subsection{Ablation Study}
\label{subsec:ablation_studies}
\paragraph{Verifier Score Ablation.}
\input{tables/Ablation_verifier_comp}
The effects of verifier scores are shown in~\cref{tab:verifier_component_ablation}. Removing Coverage or Affinity consistently degrades Part F1 and CD across all three datasets, highlighting their roles in preventing part fragmentation. Removing the purity component reduces Part F1 while maintaining or improving Part CD. Unlike Coverage and Affinity, Purity penalizes the fusion of distinct rigid groups, providing a complementary signal for candidate selection. Removing Incompleteness yields smaller, mixed effects, possibly because overall geometric discrepancies between predicted and ground-truth shapes make it difficult to distinguish locally missing regions from complete parts. We further evaluate incompleteness detection in the supplementary material.

\vspace{-0.6em}
\paragraph{Kinematic Modeling.}
In~\cref{tab:joint_ablation}, the baseline fine-tunes PointLLM to predict URDFs directly. Explicit--latent kinematic modeling instead uses PointLLM for joint types and part relations, and a geometry-conditioned motion module for continuous joint estimation and direct limit regression. This reduces Axis and Origin errors despite a slight drop in Type accuracy. Adding latent motion grounding supervises induced part transformations and infers joint limits from learned motion responses, further improving joint and range accuracy while reducing inter-part overlap, demonstrating more accurate and geometrically plausible articulation.
\input{tables/Ablation_joint}

%% file: figures/Qualitative_result.tex
\begin{figure*}[t!]
    \centering
    \resizebox{0.98\textwidth}{!}{
        \includegraphics{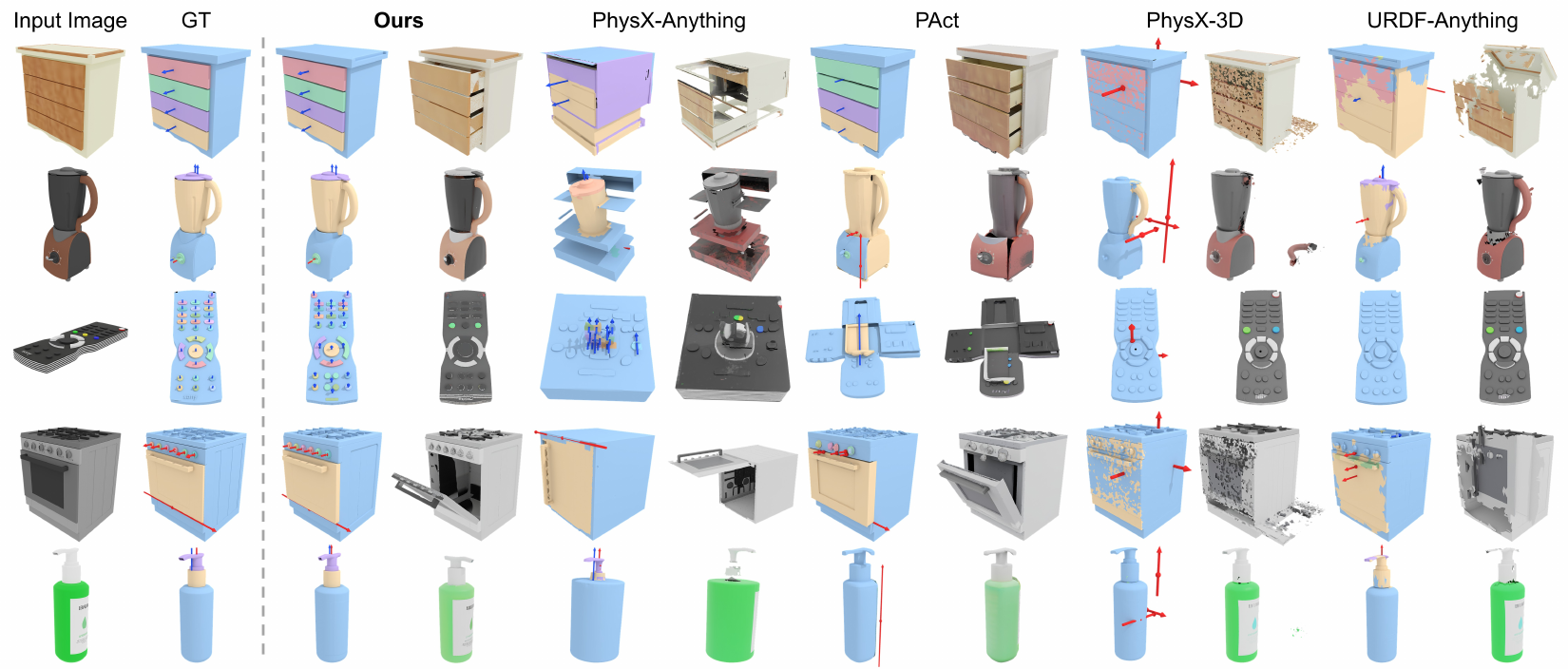}
    }
    \caption{\textbf{Qualitative comparison of articulated object generation.} Each row shows the input image, ground truth (GT), and results from our method, PhysX-Anything~\cite{cao2026physx-any}, PAct~\cite{liu2026pact}, PhysX-3D~\cite{cao2026physx}, and URDF-Anything~\cite{li2026urdf}. For each method, the left rendering shows the predicted part decomposition and joints at rest, and the right rendering shows the resulting object in an articulated state. Blue and red arrows indicate prismatic and revolute joints, respectively.}
    \label{fig:qualitative_generation}
    \vspace{-1.0em}
\end{figure*}

%% file: tables/Quanti_part_gen.tex
\begin{table}[t]
\centering
\small
\setlength{\tabcolsep}{3pt}
\renewcommand{\arraystretch}{1.00}
\caption{
\textbf{Quantitative comparison of generated part decompositions.}
$\ast$ denotes results obtained after retraining on our training sets, $\dagger$ indicates results omitted due to data leakage, and R denotes random selection from 16 generated candidates.
}
\vspace{-0.5em}
\resizebox{\linewidth}{!}{%
\begin{tabular}{@{}lcccccc@{}}
\toprule
 & \multicolumn{2}{c}{\textbf{PartNet-Mobility}}
 & \multicolumn{2}{c}{\textbf{Artiverse}}
 & \multicolumn{2}{c}{\textbf{Lightwheel}} \\
\cmidrule(lr){2-3}\cmidrule(lr){4-5}\cmidrule(lr){6-7}

\textbf{Method}
& F1$\uparrow$ & CD$\downarrow$
& F1$\uparrow$ & CD$\downarrow$
& F1$\uparrow$ & CD$\downarrow$ \\

\midrule
Articulate-Anything\cite{le2025articulate}
&0.088 &0.282 &0.098 &0.252 &0.016 &0.433 \\

URDF-Anything$^{*}$\cite{li2026urdf} 
& 0.139 & 0.195 & 0.135 & 0.178 & 0.054 & 0.267 \\

PhysX-3D\cite{cao2026physx}
& 0.115 & 0.148 & 0.130 & 0.125 & 0.044 & 0.165 \\

PhysX-Anything~\cite{cao2026physx-any}
& 0.066 & 0.359 & 0.033 & 0.328 & 0.006 & 0.548 \\

PAct$^{\dagger}$~\cite{liu2026pact}
& -- & -- & 0.095 & 0.199 & 0.053 & 0.240 \\

PartPacker@16-R~\cite{tang2026efficient}
& 0.134 & 0.177 & 0.140 & 0.167 & 0.066 & 0.228 \\

\midrule
Ours 
& \textbf{0.183} & \textbf{0.111}
& \textbf{0.179} & \textbf{0.099}
& \textbf{0.085} & \textbf{0.164} \\

\bottomrule
\end{tabular}%
}
\vspace{-1.0em}
\label{tab:quanti_part_gen}
\end{table}

%% file: tables/Quanti_joint_pred.tex
\begin{table}[t!]
\centering
\setlength{\tabcolsep}{1.5pt}
\renewcommand{\arraystretch}{1.05}
\vspace{-0.4em}
\caption{
\textbf{Joint prediction comparison across part decompositions.}
$^{*}$ denotes results after retraining on our training sets, and $^{\dagger}$ indicates results omitted for PartNet-Mobility due to data leakage.
}
\vspace{-0.5em}
\resizebox{\columnwidth}{!}{%
\begin{tabular}{@{}lccc|ccc|ccc@{}}
\toprule

\multirow{2}{*}{Model}
& \multicolumn{3}{c|}{\textbf{PartNet-Mobility}}
& \multicolumn{3}{c|}{\textbf{Artiverse}}
& \multicolumn{3}{c}{\textbf{Lightwheel}} \\

\cmidrule(lr){2-4}
\cmidrule(lr){5-7}
\cmidrule(lr){8-10}

& Type
& Axis
& Origin
& Type
& Axis
& Origin
& Type
& Axis
& Origin \\

\midrule

URDF-Anything$^{*}$
& 6.6 & 10.2 & 0.126
& 5.4 & 20.4 & 0.158
& 7.0 & 25.4 & 0.182 \\

\quad w/ Our Joints
& \textbf{8.4} & \textbf{5.6} & \textbf{0.053}
& \textbf{8.0} & \textbf{12.2} & \textbf{0.079}
& \textbf{8.9} & \textbf{6.1} & \textbf{0.059} \\

\midrule

Particulate$^{\dagger}$
& -- & -- & --
& \textbf{18.0} & 6.1 & 0.052
& \textbf{31.0} & 6.1 & 0.033 \\

\quad w/ Our Joints
& -- & -- & --
& 17.8 & \textbf{2.9} & \textbf{0.047}
& 27.6 & \textbf{1.6} & \textbf{0.030} \\

\midrule

\textbf{Ours (GT Seg)}
& 95.2 & 3.8 & 0.021
& 93.7 & 4.1 & 0.028
& 84.8 & 7.7 & 0.018 \\

\bottomrule
\end{tabular}%
}
\vspace{-1.0em}
\label{tab:joint_prediction_comparison}
\end{table}

%% file: tables/Quanti_unseen.tex
\begin{table}[h!]
\centering
\small

\setlength{\tabcolsep}{5pt}
\renewcommand{\arraystretch}{1.00}
\vspace{-0.5em}
\caption{
\textbf{Unseen-category generalization on Lightwheel.}
$^{*}$ denotes retraining on our training sets.
Bold marks best results.
}
\vspace{-0.5em}
\resizebox{\columnwidth}{!}{%
\begin{tabular}{@{}lcccccc@{}}
\toprule

\multirow{2}{*}{Model}
& \multicolumn{2}{c}{$d_{\mathrm{PC}}\downarrow$}
& \multicolumn{2}{c}{$d_{\mathrm{CDist}}\downarrow$}
& \multicolumn{2}{c}{$d_{\mathrm{gIoU}}\uparrow$} \\

\cmidrule(lr){2-3}
\cmidrule(lr){4-5}
\cmidrule(lr){6-7}

& RS & AS & RS & AS & RS & AS \\

\midrule

Articulate-Anything~\cite{le2025articulate}
& 0.773 & 0.824
& 0.595 & 0.624
& -0.422 & -0.443 \\

URDF-Anything$^{*}$~\cite{li2026urdf}
& 0.405 & 0.476
& 0.353 & 0.388
& 0.046 & 0.011 \\

PhysX-3D~\cite{cao2026physx}
& 0.450 & 0.531
& 0.449 & 0.492
& 0.037 & -0.001 \\

PhysX-Anything~\cite{cao2026physx-any}
& 0.719 & 0.782
& 0.525 & 0.570
& -0.270 & -0.299 \\

PAct~\cite{liu2026pact}
& 0.420 & 0.465
& 0.358 & 0.384
& -0.032 & -0.077 \\

\midrule

\textbf{Ours}
& \textbf{0.313} & \textbf{0.344}
& \textbf{0.293} & \textbf{0.309}
& \textbf{0.058} & \textbf{0.032} \\

\bottomrule
\end{tabular}%
}
\vspace{-1.0em}
\label{tab:ood_evaluation}
\end{table}

%% file: tables/Ablation_verifier_comp.tex
\begin{table}[t]
\vspace{-0.5em}
\centering
\small
\setlength{\tabcolsep}{5.5pt}
\renewcommand{\arraystretch}{1.0}
\caption{
\textbf{Ablation of verifier scores.}
Each variant is trained and evaluated without one of the four verifier scores.
}
\vspace{-0.5em}
\resizebox{\columnwidth}{!}{%
\begin{tabular}{@{}lcc|cc|cc@{}}
\toprule

\multirow{2}{*}{Setting}
& \multicolumn{2}{c|}{\textbf{PartNet-Mobility}}
& \multicolumn{2}{c|}{\textbf{Artiverse}}
& \multicolumn{2}{c}{\textbf{Lightwheel}} \\

\cmidrule(lr){2-3}
\cmidrule(lr){4-5}
\cmidrule(lr){6-7}

& F1$\uparrow$
& CD$\downarrow$
& F1$\uparrow$
& CD$\downarrow$
& F1$\uparrow$
& CD$\downarrow$ \\

\midrule

w/o Purity
& 0.161 & \textbf{0.109}
& 0.165 & \textbf{0.099}
& 0.080 & \textbf{0.160} \\

w/o Coverage
& 0.154 & 0.137
& 0.155 & 0.118
& 0.073 & 0.180 \\

w/o Incompleteness
& 0.160 & 0.115
& \textbf{0.179} & 0.103
& \textbf{0.088} & \textbf{0.160} \\

w/o Affinity
& 0.170 & 0.137
& 0.164 & 0.134
& 0.078 & 0.194 \\

\midrule

Full Model
& \textbf{0.183} & 0.111
& \textbf{0.179} & \textbf{0.099}
& 0.085 & 0.164 \\

\bottomrule
\end{tabular}%
}
\vspace{-1.0em}
\label{tab:verifier_component_ablation}
\end{table}

%% file: tables/Ablation_joint.tex
\begin{table}[h!]
\centering
\small
\setlength{\tabcolsep}{5pt}
\vspace{-0.3em}
\renewcommand{\arraystretch}{1.00}
\caption{
\textbf{Ablation of kinematic modeling components.}
Results are macro-averaged across three datasets.
R-IoU measures joint-range agreement with ground truth,
and AOR measures average inter-part overlap during articulation.
}
\vspace{-0.2em}
\resizebox{\columnwidth}{!}{%
\begin{tabular}{@{}cc|ccccc@{}}
\toprule

\multirow{2}{*}{\shortstack[c]{Explicit--Latent\\Kinematic Modeling}}
& \multirow{2}{*}{\shortstack[c]{Latent Motion\\Grounding}}
& \multicolumn{5}{c}{\textbf{Average}} \\

\cmidrule(lr){3-7}

& & Type$\uparrow$
  & Axis$\downarrow$
  & Origin$\downarrow$
  & R-IoU$\uparrow$ 
  & AOR$\downarrow$ \\

\midrule

$\times$ & $\times$
& 89.6 & 12.75 & 0.065 & 0.594 & 0.656 \\

\checkmark & $\times$
& 87.8 & 7.37 & 0.028 & 0.648 & 0.650 \\

\midrule

\checkmark & \checkmark
& \textbf{91.2} & \textbf{5.18} & \textbf{0.022}
& \textbf{0.654} & \textbf{0.491} \\

\bottomrule
\end{tabular}%
}
\vspace{-1.0em}
\label{tab:joint_ablation}
\end{table}

%% file: sections/5_conclusion.tex
\section{Conclusion}\label{sec:conclusion}
We present a framework for single-image articulated object generation that aligns parts with rigid motion units and connects functional knowledge to joint estimation. A kinematics-aware verifier refines and selects candidates from a frozen generator, preserving its geometric priors. Using these parts, a 3D MLLM interprets functional relationships and produces joint-token representations, which a geometry-conditioned motion module uses to predict axes, origins, and motion states. Latent motion grounding improves joint precision by supervising part transformations. Experiments on three datasets demonstrate improved part geometry across articulated states, including unseen categories.
\newpage

%% file: sections/X_suppl.tex
\clearpage
\setcounter{page}{1}
\maketitlesupplementary

\setcounter{section}{0}
\setcounter{equation}{0}
\setcounter{table}{0}
\setcounter{figure}{0}

\renewcommand{\thefigure}{S\arabic{figure}}
\renewcommand{\thesection}{\Alph{section}}
\renewcommand{\thetable}{S\arabic{table}}
\renewcommand{\theequation}{S\arabic{equation}}

\renewcommand{\theHsection}{supp.\arabic{section}}
\renewcommand{\theHsubsection}{\theHsection.\arabic{subsection}}
\renewcommand{\theHsubsubsection}{\theHsubsection.\arabic{subsubsection}}
\renewcommand{\theHfigure}{supp.\arabic{figure}}
\renewcommand{\theHtable}{supp.\arabic{table}}
\renewcommand{\theHequation}{supp.\arabic{equation}}

\etocdepthtag.toc{appendix}

\begingroup
    \etocsettagdepth{main}{none}
    \etocsettagdepth{appendix}{subsection}
    \etocsettocstyle{\section*{Contents}}{}
    \tableofcontents
\endgroup

\newpage

\section{Details of the Part Verifier}
\subsection{Architecture}
\label{sec:verifier_architecture}
Given a candidate decomposition $\mathcal{P}^{(n)}=\{P_k^{(n)}\}_{k=1}^{M^{(n)}}$, we sample surface points from each part in proportion to its surface area, with a minimum allocation to preserve small parts. Each point is represented by its 3D coordinates and frozen PartField features~\cite{liu2025partfield}, which are projected into a shared feature space.

For each part $P_k^{(n)}$, four learnable queries shared across parts aggregate its point features through two cross-attention blocks, and their outputs are averaged to form a part token $\mathbf{v}_k^{(n)}$. Together with a learnable object token $\mathbf{v}_0^{(n)}$, the part tokens are processed by four transformer layers that combine self-attention among tokens with cross-attention to frozen DINOv2 image features~\cite{oquab2023dinov2}.

Separate MLP heads predict part-level purity $\hat{\rho}_k^{(n)}$ and coverage $\hat{\kappa}_k^{(n)}$ from the final part tokens, and object-level geometric incompleteness $\hat{m}^{(n)}$ from the final object token. Pairwise rigid affinity $\hat{a}_{kk'}^{(n)}$ is predicted using a shared MLP $g$. To ensure symmetry, we average the logits from both input orders:
\begin{equation}
\hat{a}_{kk'}^{(n)} = \sigma\!\left(
\frac{
g([\mathbf{v}_k^{(n)};\mathbf{v}_{k'}^{(n)}])
+
g([\mathbf{v}_{k'}^{(n)};\mathbf{v}_k^{(n)}])
}{2}
\right),
\end{equation}
where $\sigma(\cdot)$ denotes the sigmoid function. This formulation guarantees $\hat{a}_{kk'}^{(n)}=\hat{a}_{k'k}^{(n)}$.

\subsection{Training Decomposition Construction}
\label{sec:decomposition_dataset}
We construct augmented part decompositions from ground-truth (GT) rigid groups to train the Part Verifier. GT groups are derived from dataset annotations and URDF structures. To create varying part granularity, we first divide each GT rigid group into smaller fragments using dataset-specific part hierarchies or PartField~\cite{liu2025partfield} feature clustering. We then randomly merge some fragments within each GT rigid group to produce different degrees of fragmentation. To simulate over-merging, we additionally fuse spatially adjacent fragments from different GT rigid groups. We further introduce small fragmented pieces and boundary errors by separating small surface regions into distinct parts or reassigning patches across GT group boundaries. These operations modify part assignments while preserving the underlying object geometry.

To simulate geometric incompleteness, we additionally generate incomplete decompositions by removing surface regions covering 1--35\% of the object surface from either GT or augmented decompositions. Unlike the preceding operations, this removes surface points rather than changing their part assignments, allowing the verifier to distinguish missing geometry from incorrect part boundaries.

\subsection{Effect of the Number of Candidates}
\label{sec:ablation_number_of_can}
We evaluate the effect of candidate pool size by varying the number of PartPacker-generated decompositions $N\in\{2,4,8,16\}$ provided to the verifier. As shown in~\cref{tab:num_candidates}, increasing $N$ generally improves part decomposition quality across all three datasets. While Part CD is lowest at $N=8$ on Lightwheel, $N=16$ achieves the highest Part F1 across all datasets with competitive Part CD, supporting our choice of $N=16$.
\input{tables/Ablation_num_candidates}

\subsection{Affinity Threshold \texorpdfstring{$\tau_a$}{tau_a}}
\label{sec:affinity_ablation}
We evaluate the effect of the rigid-affinity threshold $\tau_a$, which determines whether parts are merged during consolidation. As shown in~\cref{tab:affinity_threshold}, performance remains relatively stable across different thresholds. The selected threshold $\tau_a=0.15$ achieves the highest Part F1 on PartNet-Mobility and Artiverse and the lowest Part CD across all three datasets. Although Lightwheel achieves slightly higher Part F1 at $\tau_{a}=0.5$, these results support our choice of $\tau_a=0.15$.
\input{tables/Ablation_affinity_threshold}

\subsection{Geometric Incompleteness Detection}
\label{incompletness_ablation}
We evaluate the incompleteness predictor on held-out augmented decompositions from PartNet-Mobility and Artiverse. Incomplete samples are constructed by removing surface regions, while complete samples retain their geometry despite possible part merging or fragmentation.

We report the area under the receiver operating characteristic curve (AUROC), which summarizes the trade-off between the true positive rate and false positive rate across different thresholds. It reflects how reliably the predictor assigns higher incompleteness scores to incomplete candidates than to complete ones, with 0.5 indicating random discrimination and 1.0 indicating perfect separation. We additionally report Recall and false positive rate (FPR) at the inference threshold $\tau_m=0.9$. Recall measures the proportion of incomplete candidates correctly rejected, while FPR measures the proportion of complete candidates incorrectly rejected.

As shown in~\cref{tab:incompleteness_detection}, the full verifier achieves substantially higher AUROC than the variant without incompleteness supervision. At $\tau_m=0.9$, it rejects 68.7\% of incomplete candidates while incorrectly filtering 9.3\% of complete candidates, demonstrating its ability to distinguish missing geometry from part decomposition errors.
\input{tables/Ablation_Incompletness}
\subsection{Incompleteness Threshold \texorpdfstring{$\tau_m$}{tau_m}}
\label{incompletness_threshold_ablation}
\input{tables/Ablation_Incompletness_threshold}
\input{tables/Ablation_llm_token}
We evaluate the sensitivity of geometric incompleteness detection to the filtering threshold $\tau_m$ on held-out evaluation decompositions from PartNet-Mobility and Artiverse. Recall measures the proportion of incomplete candidates correctly rejected, while the false positive rate (FPR) measures the proportion of complete candidates incorrectly rejected. Precision indicates the proportion of rejected candidates that are actually incomplete, and detection F1 is the harmonic mean of Precision and Recall.

As shown in~\cref{tab:incompleteness_threshold}, increasing $\tau_m$ reduces FPR at the cost of lower Recall. The threshold $\tau_m=0.9$, used in our framework, achieves the highest Precision and detection F1 among the evaluated thresholds on both datasets, while minimizing the rejection of geometrically complete candidates. These results demonstrate the trade-off between detecting incomplete candidates and preserving complete ones.
\section{Details of the Kinematic Modeling}
\subsection{Motion Module Architecture}
\label{sec:motion_module}
\paragraph{Local Geometric Encoding.}
For each movable DOF $j$, we sample 640 local points from the object point cloud containing 8,192 points, which is also used as input to PointLLM. Specifically, 256 points are sampled from the moving part, 128 from nearby contact regions, and 256 from the remaining surrounding parts. Contact points are sampled from the 256 points on other parts closest to the moving part. The coordinates are normalized at the object level and further centered at the moving part centroid $\mathbf{c}_j$, without additional scaling. Each point is represented by its relative coordinates, Fourier positional features, RGB values, a moving-part indicator, and a semantic-role embedding. The semantic-role embeddings are obtained by projecting PointLLM token embeddings of part-role descriptions, using GT roles during training and predicted roles during inference. A two-layer transformer encoder with six attention heads produces 384-dimensional point features, with self-attention restricted to each DOF's local point cloud.
\vspace{-1.0em}
\paragraph{Joint and Pose Query Decoding.}
The final hidden state $\mathbf{h}_j$ of each \texttt{<JOINT>} token is projected through separate MLPs into a joint query $\mathbf{z}_j$ and a base pose query. Three motion-conditioned pose queries are constructed by adding sinusoidal embeddings of sampled conditioning values to the base pose query, as described in Sec.~3.4 of the main paper. All joint and pose queries are processed through six attention blocks, each consisting of self-attention, geometric cross-attention, and a feed-forward network. Self-attention operates jointly across all joint and pose queries of the object, allowing information exchange among different DOFs. In contrast, geometric cross-attention is restricted to the corresponding DOF's local point features, which serve as fixed keys and values throughout the blocks.

\subsection{Effect of Functional Knowledge on Geometry-Grounded Joint Estimation}
\label{sec:effectiveness_of_fun_know}
We evaluate the contribution of MLLM-derived joint-token representations by comparing them with learnable queries under the same motion module architecture. For the learnable-query baseline, joint types and parent--child relationships are predicted using additional classification and pairwise relation heads, respectively. The classification head predicts one of four joint types ($\mathrm{fixed}$, $\mathrm{prismatic}$, $\mathrm{revolute}$, or $\mathrm{continuous}$) using cross-entropy loss, while the relation head predicts parent--child scores using weighted binary cross-entropy. A kinematic tree is then constructed from the predicted relations using Edmonds' algorithm. Both heads are trained with unit loss weights.

Both variants are evaluated using GT part decompositions to eliminate errors from part segmentation. As shown in~\cref{tab:joint_hidden_ablation}, MLLM-derived joint-token representations consistently improve Type accuracy and reduce Axis and Origin errors across all three datasets. These results demonstrate the benefit of contextualized kinematic representations over learnable queries for joint estimation.

\section{Additional Full-Pipeline Evaluations}
\subsection{Additional Baseline Comparisons.}
\label{additional_results_for_new}
\input{tables/Additional_arti_gen}
\cref{tab:additional_arti_gen_results} provides additional comparisons with methods that train articulation-specific part generators~\cite{he2026spark,wu2026urdf} or infer part decomposition and kinematic parameters from reconstructed object-level geometry~\cite{li2026monoart,li2026particulate}. The former may compromise pretrained geometric priors through articulation-specific training, while the latter depend on the initially reconstructed geometry, limiting the recovery of missing or occluded moving components.

For joint estimation, existing approaches employ direct parameter regression~\cite{wu2026urdf,li2026monoart} or rendering-based refinement~\cite{he2026spark}. Instruct-Particulate~\cite{li2026instruct} also infers articulation from object-level geometry using VLM-derived kinematic specifications, relying on direct joint regression and endpoint-position supervision rather than supervising the 3D transformations induced by predicted joints across sampled motion states. Here, its implementation was not publicly available at the time of our evaluation, preventing a direct quantitative comparison.

In contrast, our method preserves pretrained geometric priors by keeping the part-aware generator frozen, while refining candidate decompositions to align with rigid motion units. It further grounds MLLM-derived functional knowledge in local 3D geometry for precise joint estimation and directly supervises the transformations induced by predicted joints across sampled motion states. Our method achieves the lowest distance errors and highest generalized IoU across all three datasets in both RS and AS, demonstrating superior part-level geometric accuracy that extends to articulated configurations.

\subsection{Generalization to Unseen Categories.}
\label{unseen_results_for_new}
\cref{tab:lightwheel_unseen} further evaluates generalization on 91 objects from six unseen Lightwheel~\cite{lightwheel2025simready} categories. Our method consistently achieves the lowest distance errors and highest generalized IoU in both RS and AS. Compared with the strongest baseline, our method reduces $d_{\mathrm{PC}}$ by 15.6\% and 22.3\% in RS and AS, respectively. These results support the effectiveness of preserving pretrained geometric priors through a frozen part-aware generator and leveraging MLLM-derived functional knowledge for kinematic estimation, enabling accurate articulated object generation beyond the training categories.
\input{tables/Additional_unseen}

\input{tables/Quanti_AOR}
\subsection{Articulation Overlap}
\label{sec:overlap_result}
\cref{tab:additional_aor} evaluates the average overlapping ratio (AOR)~\cite{liu2024cage,liu2025singapo}, which measures the volumetric overlap between sibling-part bounding boxes across articulated states as a proxy for geometric interference. We also report the number of objects for which AOR is defined. Our method achieves the lowest reported AOR on Artiverse (0.57) and Lightwheel (0.68), while maintaining relatively low overlap on PartNet-Mobility (3.25). Although PhysX-3D~\cite{cao2026physx} reports low AOR, its results are computed from only 1--3 valid objects per dataset, limiting their reliability. Articulate-Anything~\cite{le2025articulate} and PhysX-Anything~\cite{cao2026physx-any} also achieve low AOR on certain datasets, but these values should be interpreted alongside their part geometry accuracy. Articulate-Anything assembles retrieved database parts, which may differ from the target instance, while PhysX-Anything exhibits substantial geometric discrepancies from the target geometry. As shown in Tab.~2, both methods yield considerably lower Part F1 and higher Part CD than ours and most other baselines, making it difficult to determine whether their low AOR reflects reduced geometric interference in geometrically faithful reconstructions. In contrast, our method combines accurate part decompositions with low sibling-part overlap, suggesting reduced geometric interference during articulation. These results are also consistent with our motion grounding, which learns bounded motion responses from sampled conditions both within and beyond valid joint ranges.

\input{tables/Ablation_Verification}
\subsection{Effect of Kinematics-Aware Part Verification.}
\label{sec:part_verifiaction_ablation}
\cref{tab:part_verification_full} evaluates the contribution of our Part Verifier to both part geometry and full-pipeline articulated reconstruction. We compare against the average performance of 16 PartPacker candidates (PartPacker@16-R) and a single candidate generated with seed 0, using the same downstream kinematic estimation module for all variants. Our method consistently achieves the highest Part F1 and lowest Part CD across all three datasets, demonstrating that kinematics-aware refinement and selection improve the alignment of generated decompositions with rigid motion units. These improvements also extend to full-pipeline reconstruction, where our method achieves the lowest distance errors and highest generalized IoU in both RS and AS across all datasets. In particular, compared with the single-candidate baseline, our method reduces AS $d_{\mathrm{PC}}$ from 0.438 to 0.304 on PartNet-Mobility, 0.410 to 0.313 on Artiverse, and 0.480 to 0.365 on Lightwheel. These results indicate that improving part decomposition quality also benefits downstream articulated reconstruction, rather than merely improving rest-state geometry.

\subsection{Limitations}
\label{sec:limitations}
Our framework represents articulated objects as rigid parts connected by a rooted kinematic tree, without explicitly modeling closed-loop kinematic constraints or non-rigid deformation. Extending the formulation to these settings would require additional structural constraints and richer motion representations. As illustrated in~\cref{fig:additional_quali_v1,fig:additional_quali_v2,fig:additional_quali_v3}, some generated meshes exhibit local geometric artifacts, such as partially filled openings that should remain unobstructed. In addition, generating and verifying multiple candidate decompositions introduces additional computation at inference. Future work could explore adaptive candidate generation and early stopping to reduce this overhead while maintaining the quality of the selected decompositions.

\section{Downstream Robot Manipulation}
\label{sec:robot}
We evaluate whether the generated articulated assets support robot manipulation in simulation. We use the same pretrained $\pi_{0.5}$-DROID policy~\cite{intelligence2025pi_, khazatsky2024droid} for all methods without additional training or fine-tuning, assessing the utility of the generated assets under a common control and simulation setup. Detailed visualizations of the robot manipulation experiments are provided in the accompanying \textbf{Supplementary Video}.

\paragraph{Experimental setup.}
Experiments are conducted in Isaac Sim~\cite{nvidia_isaac_sim} using a Franka Panda arm equipped with a Robotiq 2F-85 gripper and 15\,Hz control. The policy uses external and wrist-camera observations together with a language instruction. We consider three closing tasks: a revolute door initially opened by $45^\circ$, a prismatic drawer extended by 8\,cm, and a prismatic lift-off lid raised by 5\,cm. The corresponding instructions are \textit{``close the door''}, \textit{``close the drawer''}, and \textit{``push the lid down''}. An episode succeeds if the target joint reaches within $5^\circ$ of the closed configuration for doors or 1\,cm for drawers and lids, and remains within this tolerance for 1\,s during a 30\,s episode.

\paragraph{Object selection.}
We evaluate 60 held-out objects, with 20 objects per task, comprising 14 from PartNet-Mobility~\cite{xiang2020sapien}, 24 from Artiverse~\cite{iliash2026artiverse}, and 22 from Lightwheel~\cite{lightwheel2025simready}. Objects are selected using only GT assets before simulating any generated asset. For each task, candidates with a suitable GT target part are visited in a fixed pseudo-random order. We retain the first 20 objects for which the fixed policy succeeds in at least two of three GT screening episodes. Screening seeds are disjoint from the final evaluation seeds. GT results therefore provide a reference on this selected subset rather than a performance upper bound.

\paragraph{Asset preparation.}
For each method, we use the same URDFs as in our geometric evaluation. Each asset is registered to the GT coordinate frame following our articulation evaluation protocol, isotropically scaled to the GT object size, and placed using the same placement rule. The target part is identified through the Hungarian correspondence with the GT target part. Predicted joint axes and origins are preserved apart from the shared global transformation. Joint limits are expanded where necessary to include the rest configuration. All methods use the same voxel-based collision construction and physics settings, with passive object joints and fixed damping and friction.

\paragraph{Evaluation protocol.}
Each object is evaluated under five initial conditions with position perturbations of $\pm 3$\,cm and yaw perturbations of $\pm 5^\circ$, shared across methods, yielding 300 episodes per method. An asset is considered executable if its matched target part has the correct joint type, is movable, and can reach the prescribed initial configuration after the preparation above. All scheduled episodes are included in the overall success rate, with non-executable assets counted as failures. Episodes with target-part motion before robot contact also count as failures. We additionally report success rates on each method's executable subset. Confidence intervals for differences between methods are computed using 10{,}000 paired bootstrap resamples over objects, retaining all five episodes of each sampled object.
\input{tables/robotics_simulation}
\paragraph{Results.}
As shown in~\cref{tab:robot}, our method achieves an overall success rate of 33.3\%, compared with 21.0\% for SPARK and 4.7\% for MonoArt. The paired improvements are 12.3 percentage points (95\% CI: $[3.0,21.7]$) and 28.7 percentage points (95\% CI: $[19.7,37.7]$), respectively. Ours and SPARK each produce 40 executable assets, although their executable subsets differ. On the 27 objects executable for both methods, our method retains an advantage of 18.5 percentage points (95\% CI: $[3.7,33.3]$), showing that the improvement persists when evaluated on the same executable objects.

No pre-contact motion failures occur for our method, compared with 23 episodes for SPARK and 17 for MonoArt. Performance remains below the GT reference. Failure to recover the target as a separate movable part accounts for 13 of our 20 non-executable assets. These results demonstrate improved downstream manipulation performance with our generated assets under a fixed policy and shared simulation protocol.

\section{Additional Qualitative Comparison}
We encourage readers to refer to the accompanying \textbf{Supplementary Video} for further visual comparisons of the generated objects and their articulated motions.

~\cref{fig:additional_quali_v1,fig:additional_quali_v2,fig:additional_quali_v3} provide additional comparisons across diverse object categories, illustrating differences in both part decomposition and articulated configurations.
Several baselines recover recognizable overall shapes but fail to consistently separate independently moving components.
For example, MonoArt and Particulate leave drawers undifferentiated from their surrounding structures in several cabinet and desk examples in ~\cref{fig:additional_quali_v1}.
Other results exhibit substantial geometric deviations, as seen in the faucet and blender generated by PhysX-Anything in ~\cref{fig:additional_quali_v2}, or fragmented structures after articulation, such as MonoArt's eyeglasses in ~\cref{fig:additional_quali_v3}.

Our method recovers distinct movable parts while preserving the surrounding object structure.
The cabinet and desk examples reveal drawer interiors as the drawers slide outward, while the dispenser and bucket examples show pumps and handles separated from their supporting bodies.
The predicted articulation also better reflects the functional roles of these parts.
For instance, our oven door opens about a lower hinge, whereas URDF-Anything+ produces a side-opening configuration in ~\cref{fig:additional_quali_v1}.
The bucket handle in ~\cref{fig:additional_quali_v2} and lighter lid in ~\cref{fig:additional_quali_v3} further illustrate plausible rotation relative to their bases.
These examples support the importance of recovering rigid motion units and grounding their kinematic relationships in functional and geometric context.
\input{figures/Additional_Qualitative_v1}
\input{figures/Additional_Qualitative_v3}
\input{figures/Additional_Qualitative_v2}

%% file: tables/Ablation_num_candidates.tex
\begin{table}[h!]
\centering
\small
\setlength{\tabcolsep}{2pt}
\renewcommand{\arraystretch}{1.05}
\caption{
\textbf{Effect of the number of candidate decompositions $N$.}
The verifier refines and selects among $N$ candidates generated by PartPacker. Best results are highlighted in bold.
}
\vspace{-0.5em}
\begin{tabular*}{\linewidth}{@{\extracolsep{\fill}}c*{2}{c}|*{2}{c}|*{2}{c}@{}}
\toprule

& \multicolumn{2}{c|}{\textbf{PartNet-Mobility}}
& \multicolumn{2}{c|}{\textbf{Artiverse}}
& \multicolumn{2}{c}{\textbf{Lightwheel}} \\

\cmidrule(lr){2-3}
\cmidrule(lr){4-5}
\cmidrule(lr){6-7}

\textbf{$N$}
& Part F1$\uparrow$ & Part CD$\downarrow$
& Part F1$\uparrow$ & Part CD$\downarrow$
& Part F1$\uparrow$ & Part CD$\downarrow$ \\

\midrule

2
& 0.156 & 0.129
& 0.160 & 0.112
& 0.076 & 0.174 \\

4
& 0.161 & 0.118
& 0.161 & 0.106
& 0.076 & 0.165 \\

8
& 0.168 & 0.115
& 0.168 & \textbf{0.099}
& 0.081 & \textbf{0.160} \\

\textbf{16}
& \textbf{0.183} & \textbf{0.111}
& \textbf{0.179} & \textbf{0.099}
& \textbf{0.085} & 0.164 \\

\bottomrule
\end{tabular*}
\label{tab:num_candidates}
\vspace{-1.2em}
\end{table}

%% file: tables/Ablation_affinity_threshold.tex
\begin{table}[h!]
\centering
\small
\setlength{\tabcolsep}{2.5pt}
\renewcommand{\arraystretch}{1.00}
\caption{
\textbf{Effect of the rigid-affinity threshold $\tau_a$} on part decomposition quality. The threshold controls part merging during verifier-guided consolidation. Best results are highlighted in bold.
}
\vspace{-0.5em}
\resizebox{\linewidth}{!}{%
\begin{tabular}{@{}c*{2}{c}|*{2}{c}|*{2}{c}@{}}
\toprule
& \multicolumn{2}{c|}{\textbf{PartNet-Mobility}}
& \multicolumn{2}{c|}{\textbf{Artiverse}}
& \multicolumn{2}{c}{\textbf{Lightwheel}} \\

\cmidrule(lr){2-3}
\cmidrule(lr){4-5}
\cmidrule(lr){6-7}

$\tau_a$
& Part F1$\uparrow$ & Part CD$\downarrow$
& Part F1$\uparrow$ & Part CD$\downarrow$
& Part F1$\uparrow$ & Part CD$\downarrow$ \\

\midrule
0.10
& 0.182 & \textbf{0.111}
& 0.176 & 0.101
& 0.086 & 0.165 \\

\textbf{0.15}
& \textbf{0.183} & \textbf{0.111}
& \textbf{0.179} & \textbf{0.099}
& 0.085 & \textbf{0.164} \\

0.30
& 0.179 & 0.115
& 0.175 & 0.103
& 0.087 & 0.170 \\

0.50
& 0.175 & 0.115
& 0.174 & 0.105
& \textbf{0.088} & 0.167 \\

0.70
& 0.174 & 0.119
& 0.175 & 0.104
& 0.086 & 0.173 \\

0.90
& 0.177 & 0.121
& 0.175 & 0.107
& 0.085 & 0.180 \\
\bottomrule
\end{tabular}%
}
\label{tab:affinity_threshold}
\vspace{-1.2em}
\end{table}

%% file: tables/Ablation_Incompletness.tex
\begin{table}[t!]
\centering
\small
\setlength{\tabcolsep}{2pt}
\renewcommand{\arraystretch}{1.00}
\caption{
\textbf{Evaluation of geometric incompleteness detection} on held-out augmented decompositions from PartNet-Mobility and Artiverse. AUROC measures discrimination between complete and incomplete candidates. Recall and FPR are reported as percentages, pooled across both datasets, at the inference threshold $\tau_m=0.9$.
}
\vspace{-0.5em}
\begin{tabular*}{\linewidth}{@{\extracolsep{\fill}}l*{2}{c}|*{2}{c}@{}}
\toprule
& \multicolumn{2}{c|}{\textbf{AUROC}$\uparrow$}
& \multicolumn{2}{c}{$\tau_m=0.9$} \\

\cmidrule(lr){2-3}
\cmidrule(lr){4-5}

\textbf{Method}
& PartNet-Mobility & Artiverse
& Recall$\uparrow$ & FPR$\downarrow$ \\

\midrule

w/o Incompleteness
& 0.575 & 0.569
& 0.0 & \textbf{0.0} \\

\textbf{Full Verifier}
& \textbf{0.879} & \textbf{0.864}
& \textbf{68.7} & 9.3 \\

\bottomrule
\end{tabular*}
\label{tab:incompleteness_detection}
\vspace{-1.2em}
\end{table}

%% file: tables/Ablation_Incompletness_threshold.tex
\begin{table}[h!]
\vspace{-1em}
\centering
\small
\setlength{\tabcolsep}{3pt}
\renewcommand{\arraystretch}{1.00}
\caption{
\textbf{Sensitivity to the incompleteness threshold $\tau_m$} on held-out augmented decompositions. Recall, FPR, Precision, and detection F1 evaluate the rejection of incomplete candidates. Best results are highlighted in bold.
}
\vspace{-0.5em}
\begin{tabular*}{0.90\linewidth}{@{\extracolsep{\fill}}ccccc@{}}
\toprule
$\tau_m$ & Recall$\uparrow$ & FPR$\downarrow$
& Precision$\uparrow$ & F1$\uparrow$ \\
\midrule
\multicolumn{5}{c}{\textbf{PartNet-Mobility}} \\
\midrule
0.10 & \textbf{0.802} & 0.197 & 0.575 & 0.670 \\
0.30 & 0.763 & 0.145 & 0.637 & 0.695 \\
0.50 & 0.742 & 0.124 & 0.666 & 0.702 \\
0.70 & 0.719 & 0.109 & 0.687 & 0.702 \\
\textbf{0.90} & 0.703 & \textbf{0.086} & \textbf{0.731} & \textbf{0.717} \\
\midrule
\multicolumn{5}{c}{\textbf{Artiverse}} \\
\midrule
0.10 & \textbf{0.778} & 0.220 & 0.540 & 0.638 \\
0.30 & 0.735 & 0.166 & 0.594 & 0.657 \\
0.50 & 0.714 & 0.138 & 0.632 & 0.671 \\
0.70 & 0.693 & 0.120 & 0.657 & 0.675 \\
\textbf{0.90} & 0.670 & \textbf{0.100} & \textbf{0.689} & \textbf{0.679} \\
\bottomrule
\end{tabular*}
\label{tab:incompleteness_threshold}
\end{table}

%% file: tables/Ablation_llm_token.tex
\begin{table*}[t!]
\vspace{-1em}
\centering
\small
\setlength{\tabcolsep}{10.0pt}
\renewcommand{\arraystretch}{1.00}
\caption{
\textbf{Effect of joint-token representations on joint prediction.}
We compare learnable queries with MLLM-derived joint-token hidden states using the same motion module architecture. All results are evaluated using ground-truth part decompositions (GT Seg). Best results are highlighted in bold.
}
\vspace{-0.5em}
\resizebox{\textwidth}{!}{%
\begin{tabular}{@{}l*{3}{c}|*{3}{c}|*{3}{c}@{}}
\toprule

& \multicolumn{3}{c|}{\textbf{PartNet-Mobility}}
& \multicolumn{3}{c|}{\textbf{Artiverse}}
& \multicolumn{3}{c}{\textbf{Lightwheel}} \\

\cmidrule(lr){2-4}
\cmidrule(lr){5-7}
\cmidrule(lr){8-10}

\textbf{Model}
& Type$\uparrow$ & Axis$\downarrow$ & Origin$\downarrow$
& Type$\uparrow$ & Axis$\downarrow$ & Origin$\downarrow$
& Type$\uparrow$ & Axis$\downarrow$ & Origin$\downarrow$ \\

\midrule

Learnable Queries + Motion Module
& 93.6 & 5.5 & 0.024
& 92.0 & 4.9 & 0.036
& 76.6 & 11.3 & 0.026 \\

\midrule

\textbf{3D MLLM + Motion Module}
& \textbf{95.2} & \textbf{3.8} & \textbf{0.021}
& \textbf{93.7} & \textbf{4.1} & \textbf{0.028}
& \textbf{84.8} & \textbf{7.7} & \textbf{0.018} \\

\bottomrule
\end{tabular}%
}
\label{tab:joint_hidden_ablation}
\end{table*}

%% file: tables/Additional_arti_gen.tex
\begin{table*}[ht!]
\vspace{-1em}
\centering
\small
\setlength{\tabcolsep}{2pt}
\renewcommand{\arraystretch}{1.05}
\caption{
\textbf{Additional quantitative comparisons of generated part geometry} on PartNet-Mobility~\cite{xiang2020sapien}, Artiverse~\cite{iliash2026artiverse}, and Lightwheel~\cite{lightwheel2025simready} at rest (RS) and in articulated states (AS). $^{\dagger}$ indicates results omitted on PartNet-Mobility due to training data leakage. Best results are highlighted in bold.
}
\vspace{-0.5em}
\resizebox{\textwidth}{!}{%
\begin{tabular}{@{}l*{6}{c}|*{6}{c}|*{6}{c}@{}}
\toprule

& \multicolumn{6}{c|}{\textbf{PartNet-Mobility}}
& \multicolumn{6}{c|}{\textbf{Artiverse}}
& \multicolumn{6}{c}{\textbf{Lightwheel}} \\

\cmidrule(lr){2-7}
\cmidrule(lr){8-13}
\cmidrule(lr){14-19}

& \multicolumn{2}{c}{$d_{\mathrm{PC}}\downarrow$}
& \multicolumn{2}{c}{$d_{\mathrm{CDist}}\downarrow$}
& \multicolumn{2}{c|}{$d_{\mathrm{gIoU}}\uparrow$}
& \multicolumn{2}{c}{$d_{\mathrm{PC}}\downarrow$}
& \multicolumn{2}{c}{$d_{\mathrm{CDist}}\downarrow$}
& \multicolumn{2}{c|}{$d_{\mathrm{gIoU}}\uparrow$}
& \multicolumn{2}{c}{$d_{\mathrm{PC}}\downarrow$}
& \multicolumn{2}{c}{$d_{\mathrm{CDist}}\downarrow$}
& \multicolumn{2}{c}{$d_{\mathrm{gIoU}}\uparrow$} \\

\cmidrule(lr){2-3}
\cmidrule(lr){4-5}
\cmidrule(lr){6-7}
\cmidrule(lr){8-9}
\cmidrule(lr){10-11}
\cmidrule(lr){12-13}
\cmidrule(lr){14-15}
\cmidrule(lr){16-17}
\cmidrule(lr){18-19}

\textbf{Method}
& RS & AS & RS & AS & RS & AS
& RS & AS & RS & AS & RS & AS
& RS & AS & RS & AS & RS & AS \\

\midrule

SPARK~\cite{he2026spark}
& 0.513 & 0.567
& 0.406 & 0.437
& -0.084 & -0.131
& 0.399 & 0.473
& 0.323 & 0.370
& 0.041 & -0.013
& 0.599 & 0.647
& 0.453 & 0.483
& -0.155 & -0.198 \\

MonoArt~\cite{li2026monoart}
& 0.441 & 0.476
& 0.430 & 0.451
& 0.037 & 0.002
& 0.416 & 0.452
& 0.416 & 0.440
& 0.079 & 0.039
& 0.482 & 0.511
& 0.458 & 0.473
& 0.009 & -0.021 \\

URDF-Anything+~\cite{wu2026urdf}
& 0.466 & 0.508
& 0.436 & 0.457
& -0.012 & -0.053
& 0.431 & 0.476
& 0.402 & 0.431
& 0.032 & -0.023
& 0.479 & 0.522
& 0.444 & 0.472
& -0.021 & -0.068 \\

Particulate~\cite{li2026particulate}$\times$TRELLIS~\cite{xiang2025structured}$^{\dagger}$
& -- & --
& -- & --
& -- & --
& 0.302 & 0.358
& 0.294 & 0.324
& 0.200 & 0.117
& 0.358 & 0.412
& 0.353 & 0.377
& 0.083 & 0.011 \\

\midrule

\textbf{Ours}
& \textbf{0.272} & \textbf{0.304}
& \textbf{0.238} & \textbf{0.259}
& \textbf{0.184} & \textbf{0.132}
& \textbf{0.255} & \textbf{0.313}
& \textbf{0.243} & \textbf{0.284}
& \textbf{0.249} & \textbf{0.171}
& \textbf{0.322} & \textbf{0.365}
& \textbf{0.300} & \textbf{0.323}
& \textbf{0.091} & \textbf{0.035} \\

\bottomrule
\end{tabular}%
}
\label{tab:additional_arti_gen_results}
\vspace{-1.2em}
\end{table*}

%% file: tables/Additional_unseen.tex
\begin{table}[h!]
\caption{\textbf{Generalization to unseen categories on Lightwheel.}
Quantitative comparison of generated part geometry on 91 objects from six unseen categories at rest (RS) and in articulated states (AS). Best results are highlighted in bold.}
\label{tab:lightwheel_unseen}
\centering
\small
\setlength{\tabcolsep}{3pt}
\renewcommand{\arraystretch}{0.95}
\resizebox{\columnwidth}{!}{%
\begin{tabular}{lcccccc}
\toprule
\multirow{2}{*}{Method}
& \multicolumn{2}{c}{$d_{\mathrm{PC}}\downarrow$}
& \multicolumn{2}{c}{$d_{\mathrm{CDist}}\downarrow$}
& \multicolumn{2}{c}{$d_{\mathrm{gIoU}}\uparrow$} \\
\cmidrule(lr){2-3}
\cmidrule(lr){4-5}
\cmidrule(l){6-7}
& RS & AS & RS & AS & RS & AS \\
\midrule
SPARK
& 0.624 & 0.666 & 0.457 & 0.480 & -0.210 & -0.234 \\
MonoArt
& 0.487 & 0.513 & 0.467 & 0.479 & -0.001 & -0.029 \\
URDF-Anything+
& 0.522 & 0.573 & 0.463 & 0.496 & -0.073 & -0.124 \\
Particulate$\times$TRELLIS
& 0.371 & 0.443 & 0.363 & 0.397 & 0.028 & -0.047 \\
\midrule
\textbf{Ours}
& \textbf{0.313} & \textbf{0.344}
& \textbf{0.293} & \textbf{0.309}
& \textbf{0.058} & \textbf{0.032} \\
\bottomrule
\end{tabular}%
}
\end{table}

%% file: tables/Quanti_AOR.tex
\begin{table}[t]
\caption{\textbf{Articulation overlap ratio (AOR) comparison on PartNet-Mobility, Artiverse, and Lightwheel.}
Lower AOR indicates less overlap between sibling parts in articulated states. $n$ denotes the number of objects for which AOR is defined. AOR is averaged over valid objects only, and the evaluated subsets may differ across methods. $^\dagger$ indicates results omitted on PartNet-Mobility due to training data leakage.}
\label{tab:additional_aor}
\centering
\small
\setlength{\tabcolsep}{3pt}
\renewcommand{\arraystretch}{0.95}
\resizebox{\columnwidth}{!}{%
\begin{tabular}{lcccccc}
\toprule
\multirow{2}{*}{Method}
& \multicolumn{2}{c}{PartNet-Mobility}
& \multicolumn{2}{c}{Artiverse}
& \multicolumn{2}{c}{Lightwheel} \\
\cmidrule(lr){2-3}
\cmidrule(lr){4-5}
\cmidrule(l){6-7}
& AOR$\downarrow$ & $n$
& AOR$\downarrow$ & $n$
& AOR$\downarrow$ & $n$ \\
\midrule
Articulate-Anything~\cite{le2025articulate}
& 2.00 & 112 & 2.88 & 91 & 1.30 & 169 \\
URDF-Anything$^*$~\cite{li2026urdf}
& 12.60 & 119 & 12.17 & 139 & 11.05 & 202 \\
PhysX-3D~\cite{cao2026physx}
& \textbf{1.29} & 1 & 1.18 & 3 & 5.74 & 3 \\
PhysX-Anything~\cite{cao2026physx-any}
& 1.96 & 89 & 3.20 & 57 & 0.69 & 126 \\
PAct$^\dagger$~\cite{liu2026pact}
& -- & -- & 7.86 & 118 & 4.77 & 185 \\
SPARK~\cite{he2026spark}
& 8.74 & 114 & 9.72 & 117 & 4.13 & 205 \\
MonoArt~\cite{li2026monoart}
& 34.26 & 95 & 37.38 & 64 & 45.76 & 111 \\
URDF-Anything+~\cite{wu2026urdf}
& 16.11 & 28 & 11.61 & 40 & 15.06 & 27 \\
Particulate~\cite{li2026particulate}$\times$TRELLIS$^\dagger$
& -- & -- & 2.93 & 94 & 3.45 & 109 \\
\midrule
\textbf{Ours}
& 3.25 & 104
& \textbf{0.57} & 92
& \textbf{0.68} & 137 \\
\bottomrule
\end{tabular}%
}
\vspace{-1.0em}
\end{table}

%% file: tables/Ablation_Verification.tex
\begin{table}[t!]
\caption{\textbf{Effect of kinematics-aware part verification on part geometry and articulated reconstruction.}
PartPacker@16-R reports the average over 16 generated candidates, while Seed 0 uses the first candidate. All variants use the same downstream kinematic estimation module. We evaluate part decomposition and geometric accuracy at rest (RS) and in articulated states (AS). Best results are highlighted in bold.}
\label{tab:part_verification_full}
\centering
\small
\setlength{\tabcolsep}{3pt}
\renewcommand{\arraystretch}{1.05}
\resizebox{\columnwidth}{!}{%
\begin{tabular}{@{}lcccccccc@{}}
\toprule
\multirow{2}{*}{Method}
& \multicolumn{2}{c}{Part}
& \multicolumn{2}{c}{$d_{\mathrm{PC}}$}
& \multicolumn{2}{c}{$d_{\mathrm{CDist}}$}
& \multicolumn{2}{c}{$d_{\mathrm{gIoU}}$} \\
\cmidrule(lr){2-3}
\cmidrule(lr){4-5}
\cmidrule(lr){6-7}
\cmidrule(l){8-9}
& F1$\uparrow$ & CD$\downarrow$
& RS$\downarrow$ & AS$\downarrow$
& RS$\downarrow$ & AS$\downarrow$
& RS$\uparrow$ & AS$\uparrow$ \\
\midrule

\multicolumn{9}{@{}l}{\textit{PartNet-Mobility}} \\
\midrule
PartPacker@16-R
& 0.134 & 0.177
& 0.404 & 0.458
& 0.360 & 0.392
& -0.027 & -0.075 \\
PartPacker Seed 0
& 0.140 & 0.162
& 0.393 & 0.438
& 0.356 & 0.382
& -0.016 & -0.062 \\
\textbf{Ours}
& \textbf{0.183} & \textbf{0.111}
& \textbf{0.272} & \textbf{0.304}
& \textbf{0.238} & \textbf{0.259}
& \textbf{0.184} & \textbf{0.132} \\

\midrule
\multicolumn{9}{@{}l}{\textit{Artiverse}} \\
\midrule
PartPacker@16-R
& 0.140 & 0.167
& 0.370 & 0.437
& 0.344 & 0.386
& 0.043 & -0.017 \\
PartPacker Seed 0
& 0.144 & 0.167
& 0.364 & 0.410
& 0.337 & 0.367
& 0.059 & 0.007 \\
\textbf{Ours}
& \textbf{0.179} & \textbf{0.099}
& \textbf{0.255} & \textbf{0.313}
& \textbf{0.243} & \textbf{0.284}
& \textbf{0.249} & \textbf{0.171} \\

\midrule
\multicolumn{9}{@{}l}{\textit{Lightwheel}} \\
\midrule
PartPacker@16-R
& 0.066 & 0.228
& 0.420 & 0.461
& 0.369 & 0.392
& -0.066 & -0.104 \\
PartPacker Seed 0
& 0.071 & 0.222
& 0.436 & 0.480
& 0.380 & 0.405
& -0.066 & -0.110 \\
\textbf{Ours}
& \textbf{0.085} & \textbf{0.164}
& \textbf{0.322} & \textbf{0.365}
& \textbf{0.300} & \textbf{0.323}
& \textbf{0.091} & \textbf{0.035} \\
\bottomrule
\end{tabular}%
}
\end{table}

%% file: tables/robotics_simulation.tex
\begin{table}[t]
\centering
\small
\setlength{\tabcolsep}{2pt}
\renewcommand{\arraystretch}{1.05}
\caption{
\textbf{Downstream robot manipulation in simulation.}
A fixed $\pi_{0.5}$-DROID policy evaluates 60 objects across three closing tasks, with five initial conditions per object. Overall success rate (SR) includes all 300 episodes, counting non-executable assets as failures. Executability requires a matched movable part with the correct joint type and sufficient motion range. SR on executable assets is reported separately. GT serves as a reference, and best results among generated assets are in bold.
}
\label{tab:robot}
\vspace{-0.5em}
\begin{tabular*}{\linewidth}{@{\extracolsep{\fill}}lccc@{}}
\toprule
\textbf{Method}
& \shortstack{\textbf{Overall SR}\\\textbf{(\%)}$\uparrow$}
& \shortstack{\textbf{Executable}\\\textbf{assets}$\uparrow$}
& \shortstack{\textbf{SR on executable}\\\textbf{assets (\%)}$\uparrow$} \\
\midrule

\textit{GT (reference)}
& \textit{72.0}
& \textit{60/60}
& \textit{72.0} \\

\midrule

SPARK~\cite{he2026spark}
& 21.0
& \textbf{40/60}
& 31.5 \\

MonoArt~\cite{li2026monoart}
& 4.7
& 12/60
& 23.3 \\

\textbf{Ours}
& \textbf{33.3}
& \textbf{40/60}
& \textbf{50.0} \\

\bottomrule
\end{tabular*}
\vspace{-1em}
\end{table}

%% file: figures/Additional_Qualitative_v1.tex
\begin{figure*}[!p]
    \centering
    \resizebox{1.0\textwidth}{!}{
        \includegraphics{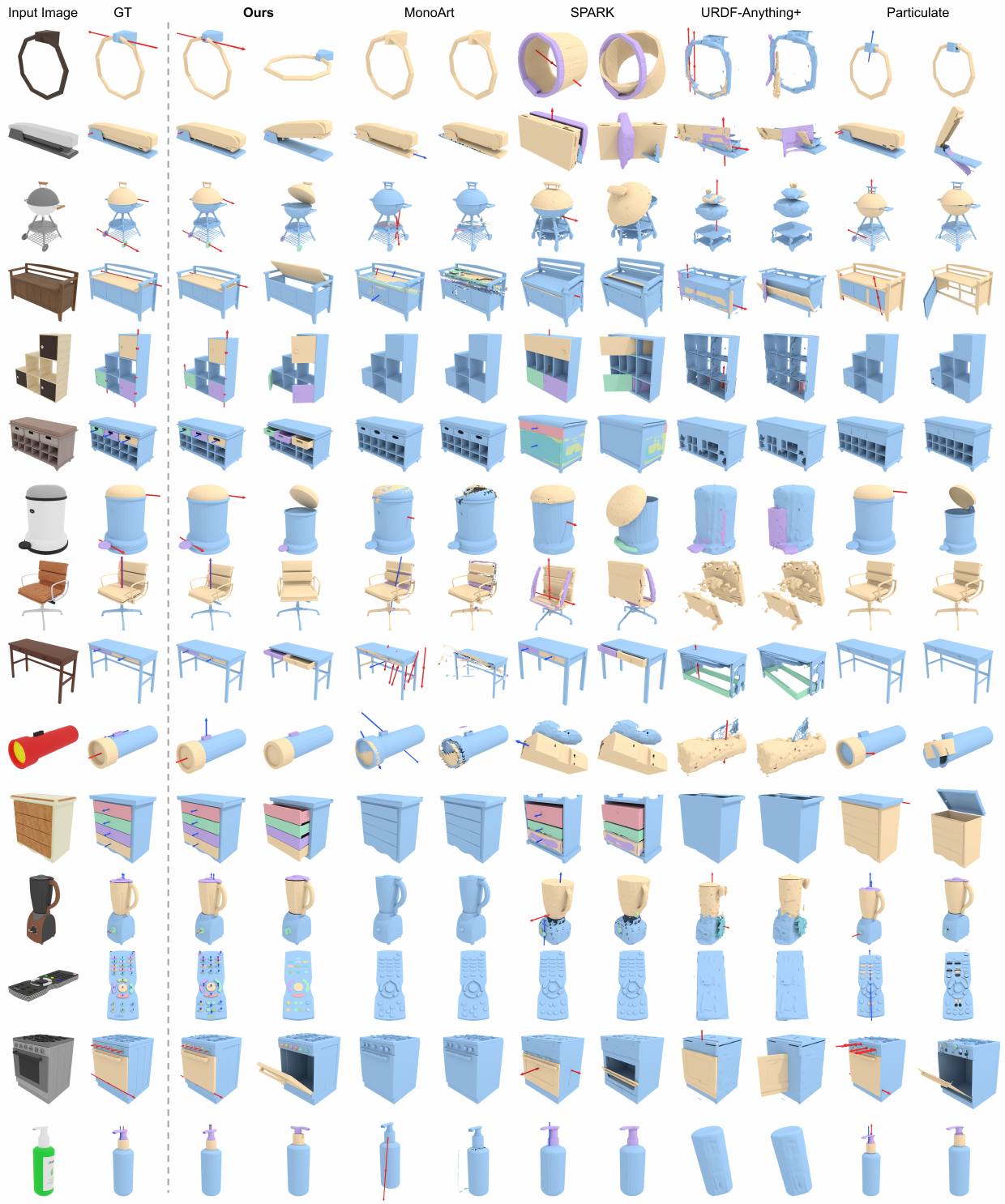}
    }
    \caption{\textbf{Qualitative comparison of articulated object generation.} Each row shows the input image, ground truth (GT), and results from our method, MonoArt~\cite{li2026monoart}, SPARK~\cite{he2026spark}, URDF-Anything+~\cite{wu2026urdf}, and Particulate~\cite{li2026particulate}. For each method, the left rendering shows the predicted part decomposition and joints at rest, and the right rendering shows the resulting object in an articulated state. Blue and red arrows indicate prismatic and revolute joints, respectively.}
    \label{fig:additional_quali_v1}
    \vspace{-1.0em}
\end{figure*}

%% file: figures/Additional_Qualitative_v3.tex
\begin{figure*}[!p]
    \centering
    \resizebox{1.0\textwidth}{!}{
        \includegraphics{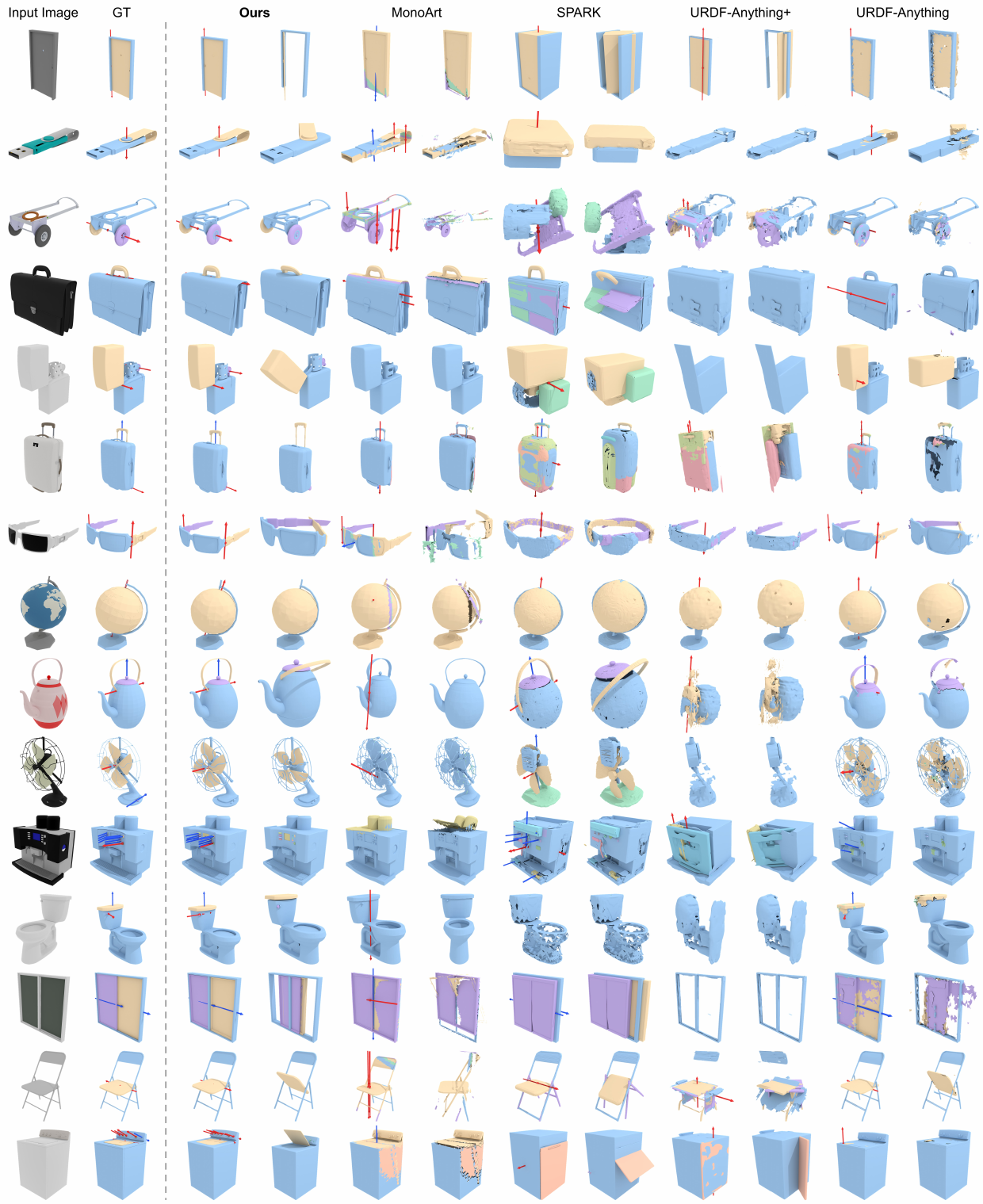}
    }
    \caption{\textbf{Qualitative comparison of articulated object generation.} Each row shows the input image, ground truth (GT), and results from our method, MonoArt~\cite{li2026monoart}, SPARK~\cite{he2026spark}, URDF-Anything+~\cite{wu2026urdf}, and URDF-Anything~\cite{li2026urdf}. For each method, the left rendering shows the predicted part decomposition and joints at rest, and the right rendering shows the resulting object in an articulated state. Blue and red arrows indicate prismatic and revolute joints, respectively.}
    \label{fig:additional_quali_v3}
    \vspace{-1.0em}
\end{figure*}

%% file: figures/Additional_Qualitative_v2.tex
\begin{figure*}[!p]
    \centering
    \resizebox{1.0\textwidth}{!}{
        \includegraphics{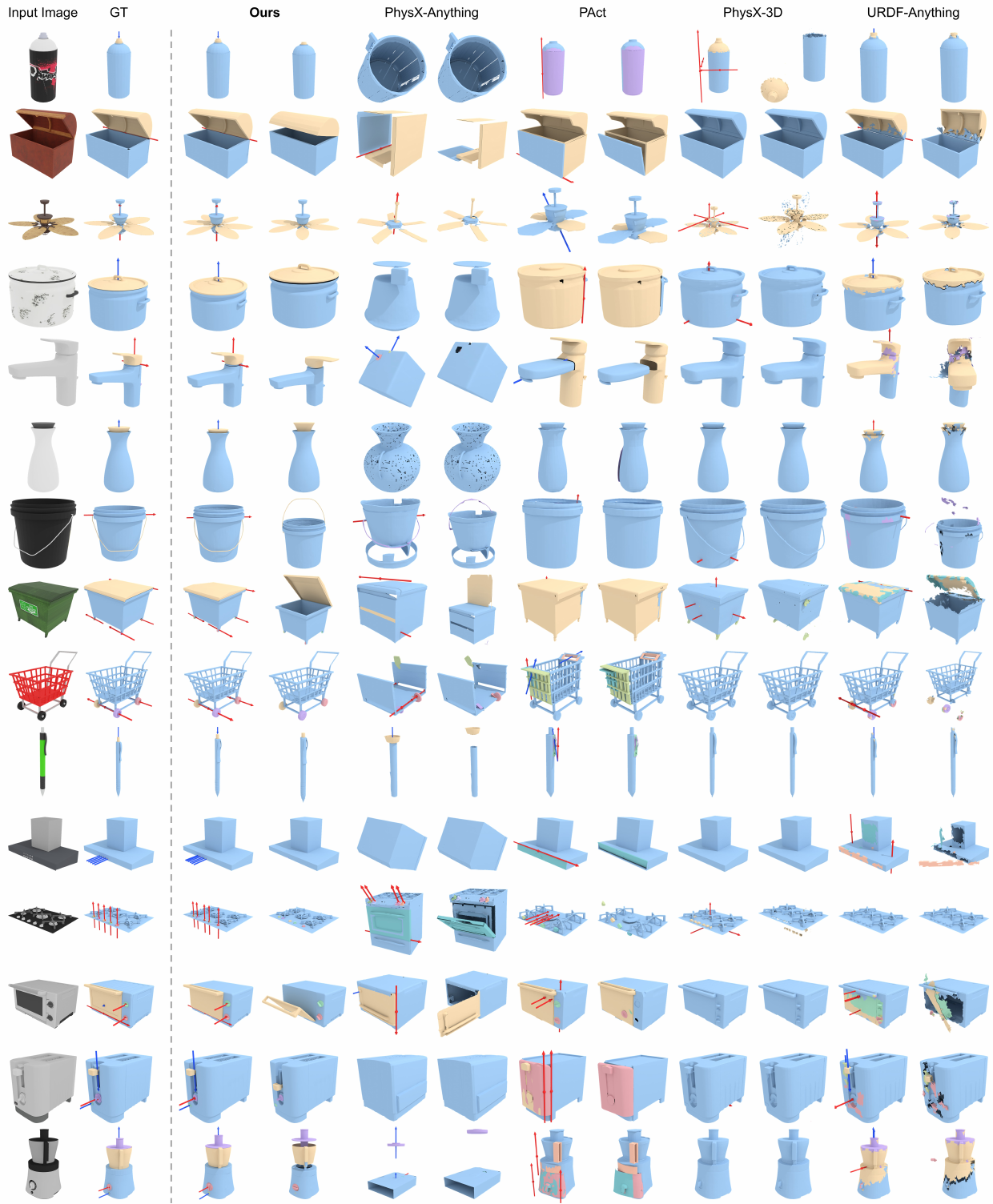}
    }
    \caption{\textbf{Qualitative comparison of articulated object generation.} Each row shows the input image, ground truth (GT), and results from our method, PhysX-Anything~\cite{cao2026physx-any}, PAct~\cite{liu2026pact}, PhysX-3D~\cite{cao2026physx}, and URDF-Anything~\cite{li2026urdf}. For each method, the left rendering shows the predicted part decomposition and joints at rest, and the right rendering shows the resulting object in an articulated state. Blue and red arrows indicate prismatic and revolute joints, respectively.}
    \label{fig:additional_quali_v2}
    \vspace{-1.0em}
\end{figure*}